%% file: main.tex
\pdfoutput=1
\documentclass[10pt,letterpaper]{article}
\usepackage[top=2.5cm,bottom=2.5cm,left=2.5cm,right=2.5cm,headheight=28pt,headsep=14pt,columnsep=0.65cm]{geometry}
\usepackage[T1]{fontenc}
\usepackage{newpxtext}
\usepackage[bigdelims,vvarbb]{newpxmath}
\usepackage[scaled=1.0]{zlmtt}
\usepackage{microtype}
\usepackage{setspace}
\usepackage{graphicx,booktabs,array,tabularx,amsmath,enumitem,ragged2e}
\usepackage[table]{xcolor}
\usepackage[most]{tcolorbox}
\usepackage{titlesec}
\usepackage{titletoc}
\usepackage{fancyhdr,caption}
\usepackage[below]{placeins}
\usepackage{float}
\usepackage{fontawesome5}
\usepackage[numbers,sort&compress]{natbib}
\definecolor{themeblue}{HTML}{2E5AA8}
\definecolor{ink}{HTML}{262B35}
\usepackage[colorlinks=true,linkcolor=themeblue,citecolor=themeblue,urlcolor=themeblue]{hyperref}

\hypersetup{
  pdftitle={Can Video Generation Models Really Learn to Reason?},
  pdfauthor={Hongji Chen, Jingqi Tong, Hangcheng Li, Mingzhe Li, Yurong Mou, Yongzhuo Yang, Haowei Zhang, Zile Wang, Zhide Xie, Shenling Qiu, Ke Chen, Xiaomeng Hu, Chenglin Li, Shihan Dou, Hokin Deng, Yining Zheng, Tsung-Yi Ho, Jun Zhao, Xinchi Chen},
  pdfsubject={VideoGym: multi-level generalization and full-video verification}
}
\color{ink}
\DeclareGraphicsExtensions{.pdf,.png,.jpg,.jpeg}
\input{generated/metrics.tex}

\input{generated/manuscript_metrics.tex}

\input{generated/scorer_metrics.tex}
\input{generated/strict_audit_metrics.tex}
\input{captions.tex}
\titleformat{\section}{\large\bfseries\color{themeblue}}{\thesection}{.65em}{}
\titleformat{\subsection}{\normalsize\bfseries\color{themeblue}}{\thesubsection}{.65em}{}
\titlespacing*{\section}{0pt}{10pt plus 2pt minus 2pt}{4pt plus 1pt minus 1pt}
\titlespacing*{\subsection}{0pt}{7pt plus 2pt minus 1.5pt}{3pt plus 1pt minus 0.5pt}
\renewcommand{\floatpagefraction}{.88}
\renewcommand{\arraystretch}{1.08}
\DeclareCaptionLabelSeparator{custom}{ }
\DeclareCaptionFormat{custom}{{\bfseries #1 #2} #3}
\setlist{nosep,leftmargin=16pt}
\fancypagestyle{firststyle}{
  \fancyhf{}
  \fancyhead[L]{%
    \smash{\raisebox{-2.8mm}{%
      \includegraphics[height=9.2mm]{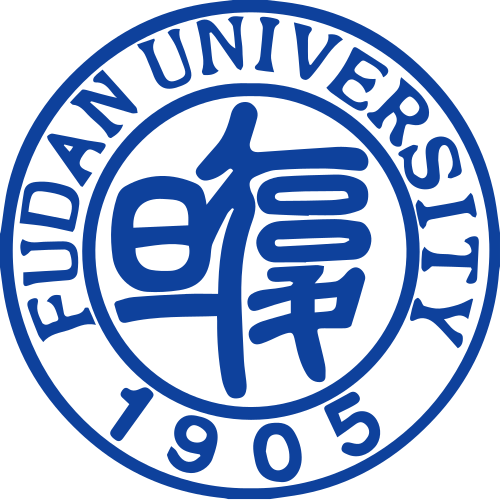}%
      \hspace{3.0mm}%
      \raisebox{0.2mm}{\includegraphics[height=8.8mm]{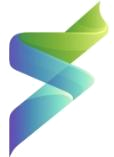}}%
      \hspace{2.8mm}%
      \raisebox{1.2mm}{\includegraphics[height=6.2mm]{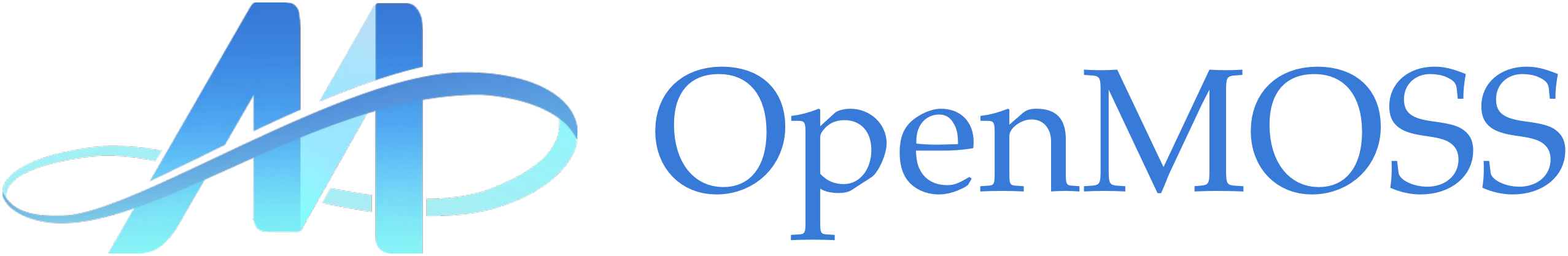}}%
    }}%
  }
  \fancyfoot[C]{\small\thepage}
  
}

\newcommand{\loss}[1]{{\scriptsize\color{red!70!black}($-$#1)}}
\newtcolorbox{takeawaybox}{
  colback=blue!8,
  colframe=blue!45,
  boxrule=0.8pt,
  arc=2mm,
  left=5pt,
  right=5pt,
  top=4pt,
  bottom=4pt,
  before skip=6pt plus 2pt minus 1.5pt,
  after skip=6pt plus 2pt minus 1.5pt,
  fontupper=\small
}
\newcommand{\paperauthors}{%
  {\centering
  {\fontsize{9.25}{13.0}\selectfont\bfseries
  \mbox{Hongji Chen\textsuperscript{1,2,3,*}},
  \mbox{Jingqi Tong\textsuperscript{1,2,3,*}},
  \mbox{Hangcheng Li\textsuperscript{1,2,3,$\ddagger$}},
  \mbox{Mingzhe Li\textsuperscript{1,2,3,$\ddagger$}},
  \mbox{Yurong Mou\textsuperscript{1,2,3,$\ddagger$}},
  \mbox{Yongzhuo Yang\textsuperscript{1,3,$\ddagger$}},\\
  \mbox{Haowei Zhang\textsuperscript{1,2,3}},
  \mbox{Zile Wang\textsuperscript{1,2,3}},
  \mbox{Zhide Xie\textsuperscript{1,2,3}},
  \mbox{Shenling Qiu\textsuperscript{1,3}},
  \mbox{Ke Chen\textsuperscript{1}},
  \mbox{Xiaomeng Hu\textsuperscript{5}},\\
  \mbox{Chenglin Li\textsuperscript{2,6}},
  \mbox{Shihan Dou\textsuperscript{1}},
  \mbox{Hokin Deng\textsuperscript{4}},
  \mbox{Yining Zheng\textsuperscript{1,2,3}},
  \mbox{Tsung-Yi Ho\textsuperscript{5}},
  \mbox{Jun Zhao\textsuperscript{1,$\dagger$}},
  \mbox{Xinchi Chen\textsuperscript{1,3,$\dagger$}}\par}
  \vskip 1.7mm
  {\fontsize{8.7}{10.8}\selectfont
  \textsuperscript{1}Fudan University\hspace{1.05em}%
  \textsuperscript{2}Shanghai Innovation Institute\hspace{1.05em}%
  \textsuperscript{3}OpenMOSS Team\hspace{1.05em}%
  \textsuperscript{4}CMU\hspace{1.05em}%
  \textsuperscript{5}CUHK\hspace{1.05em}%
  \textsuperscript{6}ZJU\par}
  \vskip 1.3mm
  {\fontsize{8.3}{10.5}\selectfont
  \textsuperscript{*}Equal contribution.\hspace{0.9em}%
  \textsuperscript{$\ddagger$}Core contributors.\hspace{0.9em}%
  \textsuperscript{$\dagger$}Corresponding author.\\
  Correspondence: \texttt{\{hongjichen25,jqtong25\}@m.fudan.edu.cn}, \texttt{\{xc\_chen,zhaoj19\}@fudan.edu.cn}\par}
  }%
}
\newcommand{\ProjectURL}{https://videogym.github.io/VideoGym/}
\newcommand{\CodeURL}{https://github.com/VideoGym/VideoGym}
\newcommand{\DatasetURL}{https://huggingface.co/datasets/OpenMOSS-Team/VideoGym-Train}
\newcommand{\BenchmarkURL}{https://huggingface.co/datasets/OpenMOSS-Team/VideoGym-Test}
\newcommand{\ModelURL}{https://huggingface.co/OpenMOSS-Team/VideoGym-LTX-2.3}
\newcommand{\hficon}{\raisebox{-0.14ex}{\includegraphics[height=1.02em]{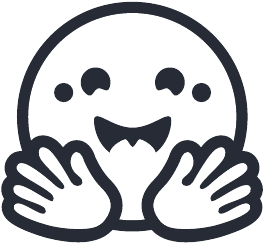}}}
\newcommand{\reslink}[3]{\href{#1}{\mbox{{\color{ink}#2}\hspace{0.38em}{\fontfamily{Spectral-LF}\fontseries{bold}\selectfont\color{themeblue}#3}}}}
\newcommand{\paperlinks}{%
  {\centering\fontsize{9.9}{12.2}\selectfont
  \reslink{\ProjectURL}{\raisebox{-0.12ex}{\faGlobeAmericas}}{Project}\hspace{1.9em}%
  \reslink{\CodeURL}{\raisebox{-0.12ex}{\faGithub}}{Code}\hspace{1.9em}%
  \reslink{\DatasetURL}{\hficon}{Dataset}\hspace{1.9em}%
  \reslink{\BenchmarkURL}{\hficon}{Benchmark}\hspace{1.9em}%
  \reslink{\ModelURL}{\hficon}{Model}\par}%
}
\begin{document}
\thispagestyle{firststyle}
{\setlength{\parskip}{0pt}
\vspace*{-4.0mm}
{\color{themeblue}\hrule height 2.5pt}
\vskip 2.4mm
{\centering
{\fontsize{17.5}{20.0}\selectfont\bfseries Can Video Generation Models Really Learn to Reason?\par}
}
\vskip 2.2mm
{\color{themeblue}\hrule height 1pt}
\vskip 3.3mm
\paperauthors
\vskip 3.2mm
\paperlinks
\begin{tcolorbox}[
  colback=themeblue!7,
  colframe=white,
  boxrule=0pt,
  arc=2.5mm,
  left=5.4mm,
  right=5.4mm,
  top=2.9mm,
  bottom=2.9mm,
  before skip=4.3mm,
  after skip=4.8mm
]
  \centering{\fontsize{10.6}{11.6}\selectfont\bfseries\color{themeblue} Abstract}\par\vskip 1.4mm
  \setstretch{1.04}\justifying\noindent{\fontsize{9.0}{11.4}\selectfont
  Recent studies suggest that pretrained video generation models already have visual reasoning potential, and apply post-training to develop generalizable reasoning. Yet a core question remains: can video generation models really learn to reason through post-training, or do they merely fit familiar task patterns? To answer this, we build VideoGym to train and evaluate models across seven generalization levels. It verifies the full video frame by frame, measuring generalization from trained tasks to combined rules, new tasks in the same categories, and another benchmark. Across these levels, tested base models can hardly complete our reasoning tasks, scoring near zero; post-trained models improve only within familiar task patterns and drop near zero on unseen tasks and on combined rules, even when each rule is mastered alone. The same generalization boundary holds across different model backbones, training sets, and SFT or RLVR post-training. Thus, current video generation models \textbf{cannot really learn to reason} through post-training alone: they replay familiar task patterns and remain \textbf{visual renderers}. Because standard video pretraining mainly teaches models to render described scenes rather than work out unknown solutions, our results suggest that building \textbf{visual reasoners} will likely require large-scale pretraining on visual reasoning tasks.\par}
\end{tcolorbox}
\noindent\begin{minipage}{\linewidth}
\centering
\includegraphics[width=\linewidth]{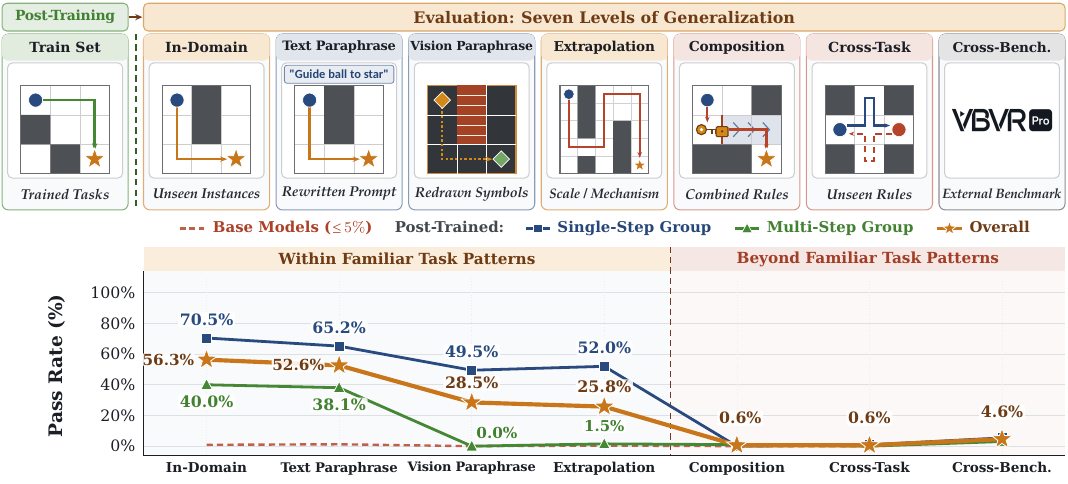}\vspace{1.9pt}
\captionof{figure}{\captionGeneralization{}}
\label{fig:boundary}
\end{minipage}
\par}
\newpage

\section{Introduction}
Recent work suggests that large-scale video pretraining across 2D graphics and 3D scenes gives video models visual, physical, and spatiotemporal priors, making them native visual reasoners~\citep{tong2025thinking,wiedemer2025video}. Building on this view, recent studies apply video generation to visual reasoning by exploring test-time reasoning across frames~\citep{wiedemer2025video,tong2025thinking} or denoising steps~\citep{wang2026demystifying,newman2026video}, and by building visual reasoning benchmarks~\citep{luo2025vreasonbench,yang2025vrbench,he2025rulerbench,liu2026risevideo,li2025viper,qi2026mmecof}. Others scale synthetic post-training with supervised fine-tuning (SFT) and reinforcement learning with verifiable rewards (RLVR) to hundreds of tasks and over a million videos~\citep{yang2025vrbench,wang2026vbvr,chen2026opencof,zhu2026videorlvr,xu2026vbvr}. With large gains on trained and out-of-domain tasks, post-training is thought to unlock general visual reasoning as in LLMs (Appendix~\ref{app:related}).

However, this view confuses rendering with reasoning: predicting tokens in LLMs and generating frames in video models differ fundamentally in data and conditioning. In LLMs and VLMs, next-token prediction over text, math, and code sees only prior context, forcing models to infer unstated steps and build reasoning priors that post-training can elicit~\citep{guo2025deepseek,tong2025gamerl,yue2025does}. Video pretraining instead pairs clips with dense captions stating what happens from start to finish~\citep{hacohen2026ltx,wan2025}; with trajectories given upfront and little visual reasoning, it trains visual renderers with weak reasoning priors~\citep{zhang2026thinking,he2025rulerbench,liu2026risevideo}. A visual reasoning task instead gives an initial image, rules, and a goal while leaving the answer unknown; a visual reasoner must work out valid intermediate states and a final answer, then render them. Closed commercial systems show promising zero-shot results on spatial, geometric, and multimodal tasks~\citep{wiedemer2025video,tong2025thinking}. However, text-heavy gains in some systems rely on built-in LLM prompt rewriting~\citep{tong2025thinking}, evaluations often rely on multi-sample or final-frame selection~\citep{wiedemer2025video,luo2025vreasonbench}, and multi-step rule execution remains brittle~\citep{luo2025vreasonbench,he2025rulerbench,li2025viper,qi2026mmecof}. Tested at pass@1 under full-video verification, the three matched open-weights base models score $0\%$ on VideoGym-Test and at most $1\%$ on VBVR-Pro Bench~\citep{xu2026vbvr}, and even the stronger open-weights base model MiniMax-H3~\citep{minimax2026h3} reaches only \MHThreeVideoGymOverallRate{} and \MHThreeVBVRRate{}.

Starting from near zero, can post-training make a video model really learn to reason, turning a visual renderer into a visual reasoner? Prior post-training studies report high scores on trained and out-of-domain tasks~\citep{yang2025vrbench,wang2026vbvr,zhu2026videorlvr,xu2026vbvr}, yet leave this open. On trained tasks, solving new instances is ambiguous: a model may work out steps from rules, or recognize a familiar layout and replay a learned pattern~\citep{kang2024world}. On out-of-domain tasks, prior suites mainly vary the scale or visual symbols of trained rules rather than testing new rules, and loose metrics reward static backgrounds, surface alignment, or valid-looking endpoints despite broken steps. Conversely, failing on unrelated problem categories could stem from missing background concepts. Evaluating within familiar problem categories isolates a decisive test: if post-training makes a video model really learn to reason rather than replay familiar solution patterns, its ability should extend \textbf{beyond single familiar task patterns}, systematically combining rules it has already mastered separately~\citep{lake2018generalization,dziri2023faith,zhao2024mathtrap} and showing meaningful transfer to new rules within the same problem categories.

To run this test, we build VideoGym, an end-to-end framework for procedural task synthesis, post-training, full-video verification, and seven-level generalization evaluation. We evaluate our full-DiT (Diffusion Transformer) model VideoGym-LTX-2.3 alongside three external models from VBVR-Pro~\citep{xu2026vbvr}: A14B SFT, plus a matched 5B SFT and 5B SFT + RLVR pair. Within familiar task patterns, post-training brings clear In-Domain gains concentrated in the Single-Step Group (marking a static answer on an unchanging scene). Yet on VideoGym-LTX-2.3, execution remains tied to training-video pace, and the Multi-Step Group (executing sequential state transitions) drops to $0\%$ when visual symbols are redrawn or task scale increases. Beyond familiar task patterns, all four post-trained models drop near $0\%$ on Composition and Cross-Task relative to their own training tasks, as well as on Cross-Benchmark transfer. On VideoGym-LTX-2.3, Composition collapses across both groups even when every component task reaches $100\%$ In-Domain accuracy. Across tested backbones, training task sets, and SFT or RLVR recipes, current video generation models without sufficient visual reasoning pretraining \textbf{cannot really learn to reason} through post-training: instead, they replay familiar solution patterns and remain \textbf{visual renderers} rather than \textbf{visual reasoners}.

Our main contributions are threefold:

\textbf{Large-scale dataset and post-training pipeline.} We build VideoGym-Train ($245{,}884$ videos across $246$ procedural tasks in $11$ task families), organized into the Single-Step Group and Multi-Step Group, and train full-DiT VideoGym-LTX-2.3 from LTX-2.3 across all $246$ tasks.

\textbf{Progressive seven-level benchmark and high-accuracy verifiers.} We build VideoGym-Test ($3{,}220$ questions across six levels) and integrate it with VBVR-Pro Bench~\citep{xu2026vbvr} ($500$ questions) under unified full-video verification to form a seven-level generalization benchmark separating generalization \emph{within familiar task patterns} from generalization \emph{beyond familiar task patterns}. Paired deterministic full-video verifiers reach $100\%$ accuracy on $8{,}880$ constructed positive and negative test videos and over $97\%$ agreement across blinded human audits.

\textbf{Systematic generalization findings.} Across base, SFT, and RLVR models on all seven levels, we show that post-training fits separate, pace-bound task templates within familiar patterns while collapsing near zero on rule composition, unseen rules, and cross-benchmark transfer, and trace prior out-of-domain optimism to extrapolation-heavy splits and loose scoring metrics.

\section{The VideoGym framework}
\label{sec:framework}
VideoGym (Figure~\ref{fig:boundary}) integrates procedural task synthesis, post-training, full-video verification, and seven-level generalization evaluation. Extending verifiable procedural game synthesis~\citep{tong2025gamerl} from static VLM question answering to full-video generation, each task pairs a procedural generator synthesizing problem instances $(I_0, P)$ and reference solution videos with a deterministic full-video verifier checking decoded videos frame by frame.

\subsection{In-Domain task set}
\label{sec:indomain}
VideoGym contains $246$ In-Domain tasks organized by problem category into $11$ task families: Geometry, Graph Theory, In-Context Learning, Rearrangement Game, Board Game, Dynamics Game, Physics, Spatial Navigation, Constraint Grid, Next State Prediction, and Spatial 3D (Appendix~\ref{app:tasks}, Table~\ref{tab:groupfamilies}). Each question gives an initial image $I_0$ and a text prompt $P$ stating the scene, rules, and target video.

\begin{figure}[!htbp]\centering\includegraphics[width=\linewidth]{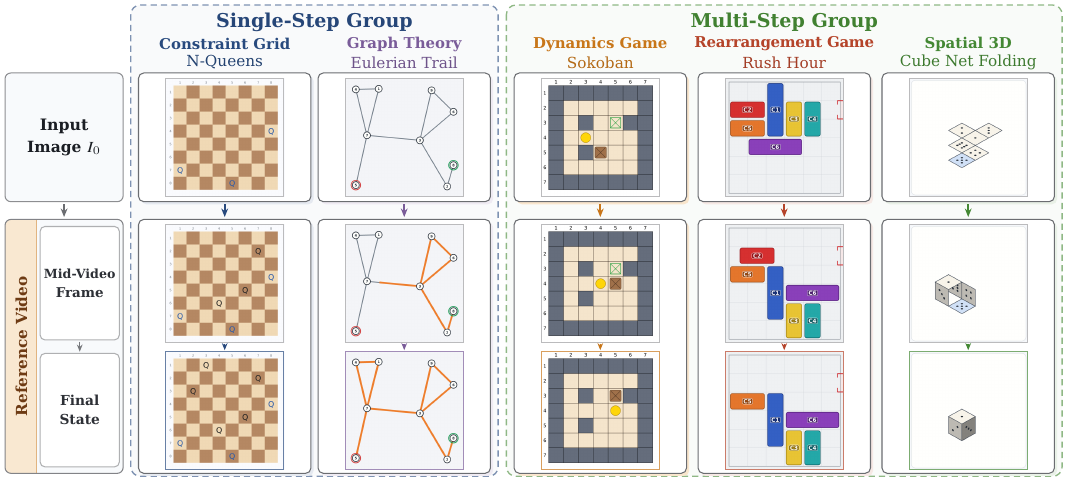}\caption{\captionTasks}\label{fig:tasks}\end{figure}

To separate marking a single answer on a static scene from tracking sequential state changes over time, we divide tasks into two groups by their rule-defined visual execution (Figure~\ref{fig:tasks}). The Single-Step Group (\SingleStepIDTasks{} tasks, \SingleStepTaskShare{}) either marks one fixed answer or construction on an unchanging puzzle (such as placing queens in N-Queens or revealing an Eulerian trail) or applies one simultaneous grid update; even when strokes are drawn progressively across frames, the underlying puzzle state never changes. The Multi-Step Group (\MultiStepIDTasks{} tasks, \MultiStepTaskShare{}) executes sequential state transitions or chained transformations (such as pushing boxes in Sokoban, navigating mazes under local step mechanics, sliding cars in Rush Hour, or folding a 3D net), where each stage updates the state for the next. ``Single-step'' and ``multi-step'' describe visual execution rather than internal search depth or frame count: solving N-Queens or an Eulerian trail still requires multi-step search before marking the answer, and videos in both groups span dozens of frames.

\subsection{Data synthesis and post-training}
\label{sec:training}
Using only the $246$ In-Domain generators within training parameter ranges, we synthesize VideoGym-Train ($245{,}884$ $(I_0, P)$ problem instances paired with reference solution videos, $\approx 1{,}000$ per task); no test question from any level, and no task or variant beyond In-Domain, appears in VideoGym-Train.

We train VideoGym-LTX-2.3 via full-DiT SFT on VideoGym-Train ($10$ epochs on $32$ H200 GPUs, $\approx 48$\,h) from the official LTX-2.3 base model (\texttt{ltx-2.3-22b-dev})~\citep{ltx2026}, freezing the Gemma~3 text encoder, text connectors, and Video VAE (Appendix~\ref{app:recipe}). Direct RLVR from the matched base video models faces complete reward sparsity at $0.00\%$ pass@1 across VideoGym-Test, while Stage-2 online video RLVR across $246$ tasks on a $22$B backbone is computationally prohibitive; we therefore evaluate two-stage SFT + RLVR against its matched Stage-1 SFT checkpoint via VBVR-Pro-Wan2.2-TI2V-5B and VBVR-Pro-Wan2.2-TI2V-5B-RLVR~\citep{xu2026vbvr} (Section~\ref{sec:crosstask}).

\subsection{Seven levels of generalization}
\label{sec:conditions}
Using random seeds disjoint from training, we generate five test questions per VideoGym task to form VideoGym-Test ($3{,}220$ questions across six evaluation levels). Together with VBVR-Pro Bench~\citep{xu2026vbvr} ($100$ tasks, $500$ questions), evaluation spans seven progressive generalization levels defined relative to VideoGym-Train (Table~\ref{tab:conditions}; quotas in Appendix~\ref{app:tasks}).

The seven levels form two progressive stages that separate replaying familiar solution patterns from really learning to reason (Figure~\ref{fig:boundary}). \emph{Within familiar task patterns}, In-Domain evaluates unseen instances of trained tasks, while Text Prompt Paraphrase, Vision Prompt Paraphrase, and Extrapolation test a single trained task under reworded prompts, redrawn visual symbols with the same problem structure and answer, or larger scale and unseen rule conditions or boundary cases. \emph{Beyond familiar task patterns}, Composition combines rules taught only in separate training tasks (where valid solutions must obey all combined rules), Cross-Task introduces new-rule tasks in the same problem categories, and Cross-Benchmark tests transfer to VBVR-Pro Bench.

\begin{table}[!htbp]
\caption{\textbf{Seven Levels of Generalization.} Each task contributes five test questions. Levels are defined relative to VideoGym-Train.}
\label{tab:conditions}
\centering\small
{\setlength{\tabcolsep}{5.2pt}\begin{tabularx}{\linewidth}{lrr>{\raggedright\arraybackslash}X}
\toprule Level & Tasks & Questions & Evaluation Design \\
\midrule
In-Domain & 246 & 1,230 & Unseen problem instances within trained task patterns and parameter ranges.\\
Text Prompt Paraphrase & 246 & 1,230 & Synonymous instruction rewrites on the exact same 1,230 In-Domain images and problems.\\
Vision Prompt Paraphrase & 33 & 165 & Redrawn visual symbols (with matching prompt updates) keeping the exact same problem structure, rules, and answer.\\
Extrapolation & 52 & 260 & Larger grid, object, or step count ($29$ Scale), or unseen conditions and boundary cases of the same rule ($23$ Mechanism).\\
Composition & 34 & 170 & Serial chaining or joint combination of two or three rules taught only in separate tasks.\\
Cross-Task & 33 & 165 & Unseen tasks with new rules in the same problem categories as training.\\
Cross-Benchmark & 100 & 500 & Transfer from VideoGym to the full 100-task VBVR-Pro Bench.\\
\bottomrule
\end{tabularx}}
\end{table}

\subsection{Evaluation protocol}
\label{sec:verification}
Assigning tasks to these generalization levels requires knowing a model's exact training tasks and parameter ranges. Sections~\ref{sec:within}--\ref{sec:newrules} therefore evaluate VideoGym-LTX-2.3 (epochs 2--10) alongside four open-weights base models: the three matched backbones (LTX-2.3, Wan2.2-I2V-A14B, and Wan2.2-TI2V-5B) and MiniMax-H3~\citep{minimax2026h3}, a $33$B Omni-Transformer conditioned on Qwen3-VL-32B (evaluated under Reference Length on VideoGym-Test and VBVR-Pro Bench). Section~\ref{sec:crosstask} then evaluates three external models post-trained on the $1.25$M-video VBVR-Pro dataset~\citep{xu2026vbvr}, testing them relative to VBVR-Pro's $250$ training tasks and in bidirectional Cross-Benchmark transfer. These are VBVR-Pro-Wan2.2-I2V-A14B (hereafter VBVR-Pro A14B; SFT on Wan2.2-I2V-A14B), VBVR-Pro-Wan2.2-TI2V-5B (hereafter VBVR-Pro 5B SFT; Stage-1 SFT on Wan2.2-TI2V-5B, evaluated under Reference Length), and VBVR-Pro-Wan2.2-TI2V-5B-RLVR (hereafter VBVR-Pro 5B RLVR; two-stage SFT + RLVR on Wan2.2-TI2V-5B). Every model generates videos directly from $(I_0, P)$ without external LLM/VLM prompt rewriting (Appendix~\ref{app:recipe}). Because video diffusion models preset frame count before generation, we compare two duration settings on In-Domain tasks: \emph{Fixed Length} ($81$ frames, $5\,$s at $16\,$FPS), matching deployment where solution length is unknown beforehand, and \emph{Reference Length} (matching each reference video's frame count). Unless noted, we report Reference Length pass@1 (single-sample full-video pass rate using one fixed generation seed per model; Table~\ref{tab:sampling}) so failures never stem from wrong frame counts.

Every VideoGym-Test task pairs with a deterministic binary verifier that parses visual states across decoded frames and accepts alternative valid solutions. Because VBVR-Pro Bench originally provides only a loose $[0, 1]$ continuous scorer (reported on a $0$--$100$ scale throughout to match percentage solve rates; Section~\ref{sec:metric-inflation}) rather than an exact correctness checker, we also build a dedicated deterministic binary verifier (\emph{Strict Verifier}) covering all $100$ VBVR-Pro Bench tasks (Appendix~\ref{app:strictvisual}). Both verifier suites check three conditions: (1) valid video format and initial-frame preservation (clean decoding, supported resolution, and valid frame rate and frame count), (2) valid intermediate steps across frames without scene corruption, duplicated objects, or extra edits after solving, and (3) a valid final state matching the task goal. Throughout the paper, \emph{pass rate} (or \emph{solve rate}) refers to this binary pass rate unless \emph{final-state pass rate} is specified as a diagnostic for intermediate shortcuts (Table~\ref{tab:main}; Appendix~\ref{app:checkpoints}, Table~\ref{tab:diagnostics}). Our verifiers reach $100\%$ accuracy on \ControlTotal{} VideoGym-Test (valid solutions and rule violations) and $1{,}000$ VBVR-Pro Bench (reference and static-input) control videos, with \Agreement{} and \StrictAuditFinalRate{} agreement in blinded human audits ($59/59 = 100.00\%$ on Reference Length VBVR-Pro Bench; Appendix~\ref{app:audit}).

\section{Generalization within familiar task patterns}
\label{sec:within}
We first evaluate VideoGym-LTX-2.3 \emph{within familiar task patterns} (In-Domain, Prompt Paraphrase, and Extrapolation) and check intermediate checkpoints across epochs $2$--$10$ to rule out late-epoch overfitting. Seeing where post-training succeeds, and where cracks already appear, sets up the decisive tests in Section~\ref{sec:beyond}.

\subsection{In-Domain gains and pace memorization}
\label{sec:results}
\textbf{Near-zero base models vs.\ post-trained In-Domain gains.} Open-weights base models start near zero: LTX-2.3, Wan2.2-I2V-A14B, and Wan2.2-TI2V-5B all score $0.00\%$ across VideoGym-Test (Table~\ref{tab:main}; Appendix~\ref{app:checkpoints}, Table~\ref{tab:complete}) and at most \BaseCrossMaxRate{} on officially published base-model videos for VBVR-Pro Bench (Table~\ref{tab:officialbase}). Even MiniMax-H3 reaches only \MHThreeIDRate{} In-Domain (\MHThreeIDSingleRate{} in the Single-Step Group and \MHThreeIDMultiRate{} in the Multi-Step Group; \MHThreeVideoGymOverallRate{} across VideoGym-Test and \MHThreeVBVRRate{} on VBVR-Pro Bench), confirming that stronger general rendering pretraining and a $32$B VLM encoder still provide almost no multi-step visual reasoning. Post-training lifts VideoGym-LTX-2.3 to \IDRate{} under Reference Length, splitting sharply between \SingleStepIDRate{} in the Single-Step Group and \MultiStepIDRate{} in the Multi-Step Group, where \MultiStepZeroRate{} of tasks remain at $0\%$ (Table~\ref{tab:polarization}; family breakdown in Table~\ref{tab:families}). This gap reflects a mismatch between video diffusion and sequential state tracking: Single-Step Group puzzles stay static and only require rendering one fixed answer onto the input scene, whereas Multi-Step Group tasks update the scene every step. Generating all frames jointly without explicit state updates or rule checking lets visual errors compound across steps, so any illegal mid-video transition invalidates the solution.

\begin{table}[!htbp]
\caption{\textbf{In-Domain Performance of Base and Post-Trained Models ($n = 1{,}230$).} Full-Video Pass requires valid video format, a valid full-video process, and a valid final state; Final-State Pass checks the final state alone. The Single-Step Group and Multi-Step Group contain $660$ and $570$ questions. Under Fixed Length, the three matched base models (LTX-2.3, Wan2.2-I2V-A14B, and Wan2.2-TI2V-5B) also score $0.00\%$ full-video (Table~\ref{tab:complete}) and $\le \BaseFixedMaxLastFrameRate{}$ final-state pass.}
\label{tab:main}
\centering\small
\input{generated/main_table.tex}
\end{table}

\textbf{Pace memorization: Fixed Length vs.\ Reference Length.} Even on trained In-Domain tasks, post-training memorizes \textbf{training-video pace} rather than adapting step speed or stopping once solved. Every task can finish legally within $81$ frames by stepping faster or holding the final state still, yet switching to Fixed Length ($81$ frames) cuts accuracy from \IDRate{} to \FixedRate{} (Table~\ref{tab:main}), drops \DurationCollapseTasks{} solved tasks from $100\%$ to $0\%$, and more than doubles invalid-process failures among final-state passes (\IDInvalidShare{} to \FixedInvalidShare{}; Table~\ref{tab:diagnostics}). Paired rollouts fail in both directions (Figure~\ref{fig:clock}a): shorter budgets trigger illegal multi-object moves, while longer ones cause post-solution over-editing. Because video DiTs denoise preset frames jointly, post-training binds trajectories to training frame counts; remaining evaluations therefore use Reference Length to isolate reasoning from frame-count mismatch.

\subsection{Sensitivity to visual symbols, scale, and boundary cases}
\label{sec:within-shifts}
\begin{figure}[!htbp]\centering\includegraphics[width=\linewidth]{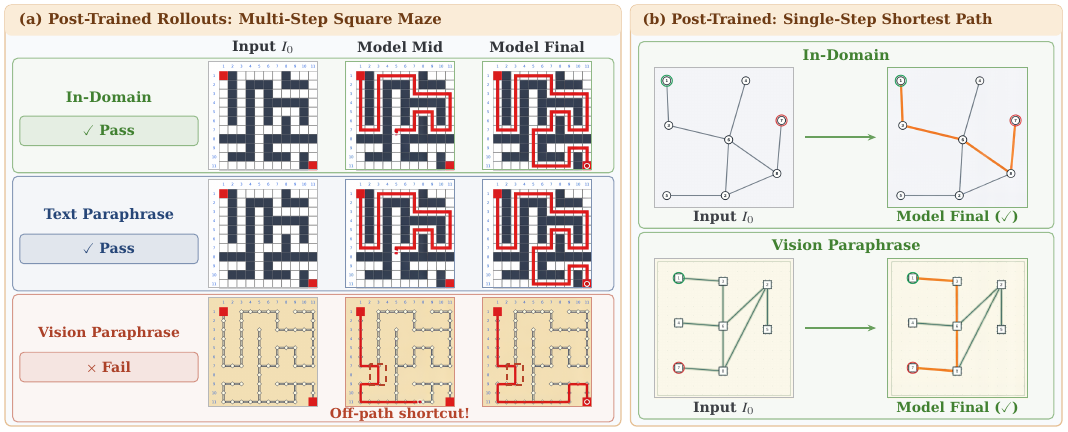}\caption{\captionPromptParaphrase}\label{fig:prompt-paraphrase}\end{figure}

\textbf{Prompt Paraphrase: robust to text rewrites, bound to visual symbols.} Rewording instructions barely affects accuracy: across all $246$ tasks, Text Prompt Paraphrase stays close to In-Domain (\TextRate{} vs.\ \IDRate{}, passing \TextRetention{} of the same solved questions; Figure~\ref{fig:boundary}). Across the $33$ paired tasks ($n = 165$; Appendix~\ref{app:checkpoints}, Table~\ref{tab:paraphrase}), redrawing visual symbols on the exact same puzzles (with matching prompt updates) causes a stark split. Text Prompt Paraphrase holds steady ($60.00\%$ vs.\ \MultimodalSourceRate{} In-Domain), whereas Vision Prompt Paraphrase drops by more than half to \MultimodalRate{}. This drop reduces the Single-Step Group ($72.63\%$ to \SingleStepVisionRate{}) and collapses the Multi-Step Group from $44.29\%$ to $0.00\%$ across all \MultiStepVisionTasks{} tasks. This contrast reveals what post-training binds rules to. Text rewrites leave frames unchanged, so the frozen Gemma~3 encoder maps synonyms to the same template, making the prompt act mainly as a task selector. Redrawing symbols alters both pixel-level Video VAE inputs and rendered appearance, breaking separate task templates tied to training visuals rather than abstract rules. On unchanging Single-Step Group scenes, visible connectivity and endpoint cues still guide some answers onto redrawn symbols (\emph{Shortest Path}; Figure~\ref{fig:prompt-paraphrase}b), whereas Multi-Step Group moves depend on local visual triggers for walls and objects, leading to illegal shortcuts once symbols change (\emph{Square Maze}; Figure~\ref{fig:prompt-paraphrase}a).

\textbf{Scale Extrapolation: static layouts scale, sequential states collapse.} Across all $52$ Extrapolation tasks, accuracy falls from $60.38\%$ on matched In-Domain sources to \ExtrapolationRate{}, splitting sharply between the Single-Step Group (\SingleStepExtrapRate{}) and the Multi-Step Group (\MultiStepExtrapRate{}; Tables~\ref{tab:projection} and~\ref{tab:n20}). Controlling for mastery sharpens this gap (Table~\ref{tab:extrapolation}): under Scale Extrapolation, $100\%$-solved Single-Step Group sources still reach \ScaleMasteredSingleRate{}, whereas the Multi-Step Group collapses to $0.00\%$ across all $20$ Scale tasks (from $45.00\%$ In-Domain, including all $100\%$-solved sources) despite longer Reference Length videos. This divide reflects single-shot scene rendering versus sequential reasoning. As a spatial renderer, a video DiT can extend one static answer onto larger grids or graphs without tracking intermediate states (\emph{Tree Path}, $10 \rightarrow 16$ nodes; Figure~\ref{fig:trajectories}a). In the Multi-Step Group, however, larger scale lengthens the causal chain of state updates; without an explicit state-transition mechanism, joint full-video denoising loses track of object identities and task rules mid-video, merging or dropping objects while jumping toward a plausible final layout (\emph{Bookshelf Sort}; Figure~\ref{fig:trajectories}c).

\textbf{Mechanism Extrapolation: boundary cases expose visual shortcuts.} Single-Step Group scaling might suggest genuine rule learning, yet Mechanism Extrapolation (unseen boundary cases of the same rule at training scale) drops even $100\%$-solved Single-Step Group sources to \MechMasteredSingleRate{} (and lowers Multi-Step Group Mechanism accuracy from $22.86\%$ to $5.71\%$; Table~\ref{tab:extrapolation}). High In-Domain and Scale scores can thus hide visual shortcuts learned from training regularities: template replay works while boundary cases align with common training patterns, but fails once the same rule requires an unfamiliar geometry or reverses a familiar progression (e.g., continuing decreasing heights $8, 6, 4$ with $6$ instead of $2$ in \emph{Size Sequence}; Figure~\ref{fig:trajectories}b). Together, Prompt Paraphrase and Extrapolation show that post-training generalizes only where visual appearance, sequence length, and training regularities stay familiar.

\subsection{Training dynamics across epochs 2--10}
\label{sec:epochs}
Because VideoGym-LTX-2.3 trains for $10$ epochs on $245{,}884$ videos, a natural question is whether these gaps (and the near-zero scores beyond familiar task patterns in Figure~\ref{fig:boundary}) stem from late-epoch overfitting after an earlier, better-generalizing checkpoint. Evaluating epochs $2$, $4$, $6$, $8$, and $10$ rules this out (Appendix~\ref{app:checkpoints}, Figure~\ref{fig:clock}b and Tables~\ref{tab:checkpoints}--\ref{tab:pairedcurve}): no level peaks early and then degrades. In-Domain and Text Prompt Paraphrase climb steadily through epoch $10$, Vision Prompt Paraphrase peaks at epoch $10$, and Extrapolation plateaus after epoch $4$, while Composition and Cross-Task remain at $\le 0.61\%$ throughout. Instead of erasing an earlier reasoning phase, longer training widens the Reference-vs.-Fixed gap more than fivefold in the Multi-Step Group while leaving paired Vision Prompt Paraphrase retention flat around $45\%$ as In-Domain doubles. Thus, SFT progressively fits separate task templates and video pace without unlocking generalizable reasoning.

\section{Generalization beyond familiar task patterns}
\label{sec:beyond}
Section~\ref{sec:within} leaves one crucial question open. The Multi-Step Group broke down under pace, symbol, and scale changes, yet the Single-Step Group still reached \SingleStepIDRate{} In-Domain, partially survived redrawn symbols, and achieved \ScaleMasteredSingleRate{} under Scale Extrapolation (for $100\%$-solved sources). Do these strong scores mean that post-training taught reusable rules at least on mastered tasks, or is the model still just replaying familiar patterns within each trained task? To separate rule learning from pattern replay, we test whether VideoGym-LTX-2.3 can move \emph{beyond} single familiar task patterns by combining separately mastered rules (Section~\ref{sec:composition}) and solving unseen rules inside familiar categories (Section~\ref{sec:newrules}). We then test whether this boundary holds across other backbones, RLVR post-training, and cross-benchmark transfer (Section~\ref{sec:crosstask}), and resolve why earlier out-of-domain evaluations looked far more optimistic (Section~\ref{sec:metric-inflation}).

\subsection{Composition: mastering rules separately does not compose them}
\label{sec:composition}
Rule composition is the cleanest direct test of whether post-training teaches reusable rules rather than separate task templates~\citep{lake2018generalization,dziri2023faith,zhao2024mathtrap}. Each of VideoGym's $34$ Composition tasks ($n = 170$) reuses exact visual conventions and combines two or three component tasks already trained separately in VideoGym-Train, ruling out unfamiliar symbols or missing domain concepts. VideoGym-LTX-2.3 averages \CompComponentMeanRate{} In-Domain accuracy on the component tasks. Under independent rule execution, multiplying component-task accuracies ($\prod_i p_i$) predicts $60.8\%$ overall and $82.9\%$ in the Single-Step Group (Appendix~\ref{app:checkpoints}, Table~\ref{tab:projection}). Yet on Composition, the Single-Step Group advantage vanishes completely: accuracy collapses across \emph{both} groups to \CompositionRate{} overall ($0.00\%$ in the Single-Step Group, $1.00\%$ in the Multi-Step Group). Even when every component task reaches $100\%$ In-Domain accuracy, Composition Task accuracy stays at \PerfectSourceRate{} (Table~\ref{tab:composition}).

\begin{table}[!htbp]
\caption{\textbf{Component Task vs.\ Composition Task Accuracy (\%) for VideoGym-LTX-2.3.} Reference Length full-video pass rates (with passed / total Composition questions in parentheses) on the main benchmark ($5$ questions per task) and expanded audit ($20$ questions per task; Appendix~\ref{app:n20}, Table~\ref{tab:n20matched}). Each Composition task combines two or three component tasks trained separately In-Domain. Task Subset filters Composition tasks by the minimum In-Domain accuracy across their component tasks; Component Task Acc.\ averages each task's mean In-Domain component-task accuracy across the subset.}
\label{tab:composition}
\centering\small
\input{generated/composition_table.tex}
\end{table}

Could this collapse reflect small-sample noise at five questions per task, or hide genuine successes among the rare passes? Expanding both the In-Domain component tasks and the Composition tasks fourfold to $20$ questions per task ($n = 680$; Table~\ref{tab:composition} and Appendix~\ref{app:n20}) rules out both possibilities. Composition accuracy stays at \NTwentyCompRate{} overall ($30$ of $34$ tasks at $0\%$) and \NTwentyCompMatchedPerfectRate{} ($8/200$) when every component task reaches $100\%$ ($7$ of $10$ such tasks stay at $0\%$, including $0.62\%$ across all $160$ Single-Step Group questions). Although the Multi-Step Group cell for $100\%$-accurate component tasks in Table~\ref{tab:composition} reads $17.50\%$, that slice contains only two tasks ($7/40$ passes); frame-by-frame inspection of all nine passing videos out of $680$ confirms that none reflects compositional generalization (Table~\ref{tab:n20audit}). Two of those seven passes (\emph{Bridge Drop} $+$ \emph{Arrow Gate}, $2/20$) occur purely because a shortest bridge path happens never to enter the arrow-constrained cell, leaving the second rule untriggered. The other five (\emph{Conveyor Belt} $+$ \emph{Bridge Drop}, $5/20$) occur solely by layout coincidence when the conveyor happens to point downward along the model's familiar bridging direction ($5$ of $7$ downward conveyors versus $0$ of $13$ pointing left, right, or up). The final two passes are isolated $1/20$ hits on \emph{Polygon Side Step} $+$ \emph{Color Cycle} (where the other $19$ rollouts fail to cycle color) and \emph{N-Queens} $+$ \emph{Star Battle} (whose component tasks reach only $10\%$ and $70\%$ In-Domain). Every surviving pass therefore reduces to an untriggered rule, a lucky layout coincidence, or an isolated hit, not rule composition. Expanding test-time sampling fivefold across five independent seeds (seeds $10$--$14$, $850$ videos; Appendix~\ref{app:n20}, Table~\ref{tab:pass5}) confirms the same collapse. Five-seed mean pass@1 stays at \PassFiveCompMeanOneRate{} ($\PassFiveCompMeanOneCount{}$), while pass@5 rises only from \CompositionRate{} ($1/170$, seed-$10$ pass@1) to \PassFiveCompRate{} ($\PassFiveCompCount{}$), with the lone added pass on \emph{Polygon Side Step} $+$ \emph{Color Cycle}. This still leaves $\PassFiveCompZeroTasks{}$ of $34$ tasks ($\PassFiveCompZeroShare{}$) at $0\%$ and final-state pass@5 at \PassFiveCompFinalRate{}.

\begin{figure}[!htbp]\centering\includegraphics[width=\linewidth]{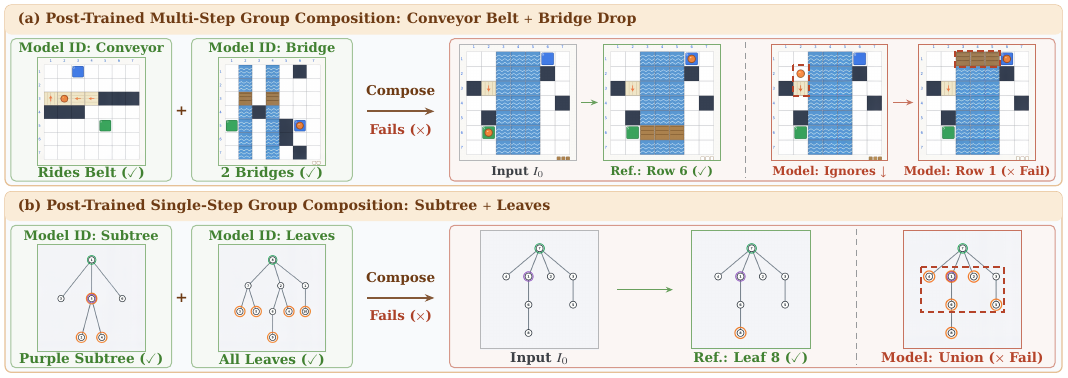}\caption{\captionComposition}\label{fig:composition}\end{figure}

Why does rule composition collapse across both groups even when every component task reaches $100\%$ accuracy? Figure~\ref{fig:composition} shows both failures. In Multi-Step Group Composition (\emph{Conveyor Belt} $+$ \emph{Bridge Drop}; Figure~\ref{fig:composition}a), valid routing must obey both transition rules at every step; when a downward conveyor blocks moving upward, the model walks straight through it to bridge row~$1$ instead of detouring across row~$6$. In Single-Step Group Composition (\emph{Subtree} $+$ \emph{Leaves}; Figure~\ref{fig:composition}b), combining two rules requires intersecting constraints on a static scene; asked to ring only leaves inside the purple subtree, the model overlays both templates into their union, ringing the whole subtree and every outside leaf.

\begin{table}[!t]
\caption{\textbf{Compositional Continual SFT from VideoGym-LTX-2.3 (Epoch 10): Pass Rate (\%).} Reference Length (passed question counts in parentheses; per-task results in Appendix~\ref{app:compsft}, Table~\ref{tab:compsftdetail}). $+$ Comp-SFT continues full-DiT SFT on $11$ Seen Compositions across five task families ($8{,}800$ disjoint-seed videos, $800$/task) mixed $1{:}2$ with $17{,}600$ VideoGym-Train replay videos.}
\label{tab:compsft}
\centering\small
\input{generated/comp_sft_table.tex}
\end{table}

Both LLMs and video models can fail at composition when familiar patterns or surface shortcuts override systematic rule execution~\citep{dziri2023faith,zhao2024mathtrap}, yet the failure here is far more fundamental. Pretrained on massive text and code, LLMs represent rules in a shared language space and generate step by step: given two mastered rules, an LLM can decompose the task, compute an explicit intermediate result, and check the second constraint before answering. Even though standard LLMs still stumble on deep multi-hop computations~\citep{dziri2023faith} or logical traps~\citep{zhao2024mathtrap}, frontier LLMs retain substantial compositional accuracy (for example, $19.4\%$ on standard frontier LLMs and up to $67.7\%$ with test-time slow thinking on MathTrap, with explicit prompts also lifting accuracy~\citep{zhao2024mathtrap}). Current video diffusion models lack both mechanisms. Without visual reasoning pretraining, post-training binds each task's initial scene and prompt to an isolated visual trajectory (\textbf{separate task templates}) rather than \textbf{composable rules}. Moreover, a video DiT denoises all frames jointly in continuous latent space instead of executing and checking rules one step at a time. When a prompt requests two trained rules together, the model cannot chain templates or intersect constraints: one template overrides the other (Figure~\ref{fig:composition}a), both collide into a visual union (Figure~\ref{fig:composition}b), or conflicting trajectories collapse into illegal mid-video shortcuts (\CompInvalidShare{} of Composition final-state passes rely on invalid intermediate transitions; Table~\ref{tab:diagnostics}).

\textbf{Does training on multi-rule videos teach generalizable composition?} To test whether Composition fails merely from seeing only single-rule videos during SFT, we continue full-DiT SFT from epoch $10$ on $8{,}800$ new videos across $11$ Composition tasks (five families) mixed $1{:}2$ with $17{,}600$ VideoGym-Train replay videos (\emph{$+$ Comp-SFT}; Appendices~\ref{app:recipe} and~\ref{app:compsft}). Replay preserves In-Domain accuracy (\IDRate{} $\rightarrow$ \CompSFTIDRate{}; Table~\ref{tab:compsft}) while Seen Compositions reach \CompSFTSeenRate{} (\CompSFTSeenNonGeomRate{} on the six non-geometry tasks; the five geometry tasks reach \CompSFTSeenGeomFinalRate{} final-state accuracy yet skip construction strokes and score $0.00\%$). Yet unseen transfer stays narrow: \CompSFTSameFamUnseenRate{} ($\CompSFTSameFamUnseenCount{}$) on the $11$ unseen tasks in trained families and $0.00\%$ on both the $12$ other-family tasks and Cross-Task. Within trained families, $9$ of $10$ passes come from two independent-rule tasks (\emph{Polygon Side Step} $+$ \emph{Color Cycle}, $5/5$; \emph{Bridge Drop} $+$ \emph{Arrow Gate}, $4/5$). The other nine tasks, where one step feeds into the next (e.g., new coupled pairings, reversing rule order, or chaining three rules), reach only $\CompSFTSameFamRestCount{}$, and the six unseen geometry tasks fail even on final state ($3/30$, $10.00\%$). Multi-rule SFT thus fits extra composite templates without teaching generalizable composition.

\subsection{Cross-Task: scaling task breadth does not transfer to unseen rules}
\label{sec:newrules}
Even if separate templates cannot compose, training across $246$ diverse tasks and $245{,}884$ videos might still build category-level reasoning priors that transfer to unseen tasks in the same domains, much as verifiable multi-game post-training transfers to unseen games in VLMs~\citep{tong2025gamerl}. Cross-Task tests this directly using $33$ unseen tasks ($n = 165$) that introduce new rules inside the \emph{exact same} $11$ problem categories, reusing the geometric primitives, graph structures, grid boards, and agent mechanics practiced throughout training. Yet pass rate falls to \CrossTaskRate{} ($1$ of $165$), and stays at \CrossTaskLastFrameRate{} even on final-state checks alone (Figure~\ref{fig:boundary}; Appendix~\ref{app:checkpoints}, Tables~\ref{tab:complete} and~\ref{tab:diagnostics}), showing that the model does not even reach valid endings via shortcuts. The drop inside the model's strongest domains is especially telling (Tables~\ref{tab:groupfamilies} and~\ref{tab:families}): even after training on $76$ Geometry tasks ($78.9\%$ In-Domain, $63.8\%$ Extrapolation) and $17$ Graph Theory tasks ($84.7\%$ In-Domain, $75.0\%$ Extrapolation) over identical shapes and graphs, accuracy drops to $1/50$ and $0/10$ once the rule changes.

Expanding evaluation fourfold to $20$ questions per task ($n = 660$; Appendix~\ref{app:n20}, Table~\ref{tab:n20}) adds zero new passes (\NTwentyCrossNewCount{}), lowering overall pass rate to \NTwentyCrossRate{} with $32$ of $33$ tasks at $0\%$. Five-seed sampling ($825$ videos; Table~\ref{tab:pass5}) likewise adds zero passes across all four new seeds (\PassFiveCrossNewCount{}), yielding a five-seed mean pass@1 of \PassFiveCrossMeanOneRate{} ($\PassFiveCrossMeanOneCount{}$) and leaving pass@5 unchanged from seed-$10$ at \PassFiveCrossRate{}. Frame-by-frame inspection of the lone passing video across all $660$ trials (\emph{Half-Plane Intersection}) confirms a visual shortcut rather than rule reading: because valid feasible regions always cover the canvas center, replaying a trained boundary-outlining pattern happens to trace the central enclosed cell once without reading half-plane directions, while the other $19$ questions fail (Table~\ref{tab:n20audit}). Unlike VLMs, which inherit a pretrained language backbone that can read a new rule and translate it into reasoning steps~\citep{tong2025gamerl}, a post-trained video DiT uses the text prompt mainly as a task selector to retrieve a trained visual trajectory (Section~\ref{sec:within-shifts}). Scaling post-training to hundreds of tasks therefore enlarges a lookup library of separate task templates, rather than teaching the model to interpret and execute a new rule over familiar shapes or graphs.

\begin{takeawaybox}
\textbf{Takeaway 1}\quad Open-weights base video models have almost no reasoning ability. Even after post-training, they do not really learn to reason: they only replay familiar patterns and cannot combine mastered rules or solve unseen tasks.
\end{takeawaybox}

\subsection{Convergence across backbones, RLVR, and benchmarks}
\label{sec:crosstask}
Could this generalization boundary stem from our specific backbone (LTX-2.3), SFT-only recipe, or per-task data scale ($\approx 1{,}000$ videos)? We test all three hypotheses at once using three external models post-trained on VBVR-Pro's $250$ tasks, which provide $1.25$M SFT videos ($5\times$ more per task) plus $50$K RL instances~\citep{xu2026vbvr}: VBVR-Pro A14B (SFT on Wan2.2-I2V-A14B), VBVR-Pro 5B SFT (Stage-1 SFT on Wan2.2-TI2V-5B), and VBVR-Pro 5B RLVR (Stage-2 DanceGRPO/CPS~\citep{xue2025dancegrpo,wang2025coefficients} RLVR from VBVR-Pro 5B SFT). Classifying VBVR-Pro Bench's $50$ out-of-domain tasks relative to VBVR-Pro's own $250$ training tasks uncovers the \textbf{exact same boundary} across all three models (Table~\ref{tab:transfer}; Appendix~\ref{app:checkpoints}, Tables~\ref{tab:cross} and~\ref{tab:vbvrgroups}). Each model gains clearly In-Domain (\VBVRAIDRate{}, \VBVRFiveSFTIDRate{}, and \VBVRFiveIDRate{}) and reproduces the same Single-Step Group advantage over the Multi-Step Group. Yet \VBVRAExtrapolationShare{}, \VBVRFiveSFTExtrapolationShare{}, and \VBVRFiveExtrapolationShare{} of their out-of-domain passes come from same-rule Extrapolation, while all three score $0.00\%$ on Composition ($n=20$) and $0.00\%$ on Cross-Task ($n=10$); Cross-Benchmark transfer to all $3{,}220$ VideoGym-Test questions provides the large-scale confirmation below.

\begin{table}[!htbp]
\caption{\textbf{Generalization Relative to Own Training Tasks and Cross-Benchmark Transfer: Pass Rate (\%).} Reference Length; parentheses give passed / total questions. Rows above the rule evaluate each model relative to its own training tasks (VideoGym-Test for VideoGym-LTX-2.3; VBVR-Pro Bench for VBVR-Pro, Table~\ref{tab:cross}); Cross-Benchmark evaluates transfer to the other suite (VBVR-Pro Bench vs.\ VideoGym-Test). $^\dagger$Unpaired visual variants in VBVR-Pro Bench (unlike VideoGym's one-to-one paired questions; Appendix~\ref{app:tasks}).}
\label{tab:transfer}
\centering\small
\input{generated/transfer_table.tex}
\end{table}

Why does RLVR fail to unlock generalizable reasoning here when it works well in LLMs and VLMs? In LLMs and VLMs, pretraining already provides broad reasoning priors, so verifiable rewards can elicit and align valid reasoning across tasks~\citep{guo2025deepseek,tong2025gamerl}. Even there, RLVR mainly concentrates sampling probability onto valid trajectories the starting model can already generate, rather than creating reasoning absent from pretraining~\citep{yue2025does}. Because base video models start near $0\%$ pass@1, direct RLVR faces complete reward sparsity, forcing Stage-1 SFT to build task competence from scratch as separate task templates. Comparing VBVR-Pro 5B SFT against VBVR-Pro 5B RLVR on the exact same $5$B backbone confirms this directly (Table~\ref{tab:transfer}): Stage-2 RLVR lifts In-Domain (\VBVRFiveSFTIDRate{} $\rightarrow$ \VBVRFiveIDRate{}) and same-rule Extrapolation (\VBVRFiveSFTExtrapRate{} $\rightarrow$ \VBVRFiveExtrapRate{}), yet leaves Composition ($0.00\%$), Cross-Task ($0.00\%$), and Cross-Benchmark transfer (\VBVRFiveSFTTransferRate{} $\rightarrow$ \VBVRFiveTransferRate{}) near zero. Although VBVR-Pro 5B RLVR also optimizes VBVR-Pro's loose reward rather than a verifier faithful to task correctness (Sections~\ref{sec:metric-inflation} and~\ref{sec:limitations}), the deeper bottleneck is structural: Stage-2 RLVR reinforces trajectories inside already-fitted SFT templates rather than creating compositional or unseen-rule reasoning (Appendix~\ref{app:related-rlvr}).

Bidirectional Cross-Benchmark transfer combines unseen tasks with new visual styling, layouts, and pacing across two independent suites, showing how tightly all four post-trained models bind to their training conventions (Table~\ref{tab:transfer}, bottom row; Table~\ref{tab:complete}). Although both suites share classic puzzles (such as mazes, symmetry, and grid or graph tasks), switching suites caps transfer at \CrossBenchmarkRange{} (\VBVRLTXRate{} for VideoGym-LTX-2.3; \VBVRATransferRate{}, \VBVRFiveSFTTransferRate{}, and \VBVRFiveTransferRate{} for VBVR-Pro A14B, 5B SFT, and 5B RLVR): familiar rules rarely survive a new benchmark's visual style and pace.

\subsection{Why prior out-of-domain evaluations looked optimistic}
\label{sec:metric-inflation}
These results pose a clear paradox: if SFT and RLVR across backbones collapse near $0\%$ on Composition and Cross-Task and below $5\%$ across benchmarks, why have prior studies reported high out-of-domain scores (e.g., $0.532$, or $53.2/100$, for VBVR-Pro A14B on VBVR-Pro OOD~\citep{xu2026vbvr})? Our audit traces this gap to two evaluation pitfalls: \textbf{coarse out-of-domain splits} and \textbf{loose verifiers}. First, coarse out-of-domain splits mix generalization within and beyond familiar task patterns. In VBVR-Pro Bench, $78\%$ ($39$ of $50$) of out-of-domain tasks are same-rule Extrapolation and $5$ are unpaired visual variants, leaving only $4$ Composition and $2$ Cross-Task tasks (Appendix~\ref{app:tasks}), so Extrapolation masks the collapse beyond familiar patterns.

\begin{figure}[H]\centering\includegraphics[width=0.93\linewidth]{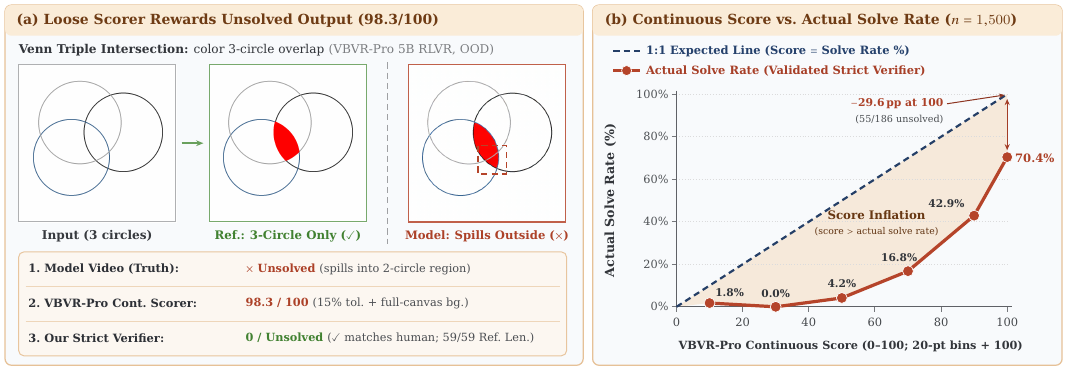}\caption{\captionScoring}\label{fig:scoring}\end{figure}

Second, VBVR-Pro's official continuous scorer ($[0, 1]$, scaled here to $0$--$100$) is too loose to reflect whether a model actually solves the task (Figure~\ref{fig:scoring}; Appendix~\ref{app:scorecritique}, Tables~\ref{tab:scorercomparison}--\ref{tab:highscorefailures}). A continuous verifier is sound in principle if its score faithfully tracks valid progress and true correctness; however, VBVR-Pro's official scorer places heavy weight on non-solving signals (such as static background preservation, layout alignment, and non-zero score floors) while using wide pixel tolerances that miss clear errors. Comparing the official scorer against actual task solve rates from our human-validated VBVR-Pro Strict Verifier (the full-video pass rates in Table~\ref{tab:transfer}) across the $1{,}500$ Reference Length videos from our three primary post-trained models (VideoGym-LTX-2.3, VBVR-Pro A14B, and VBVR-Pro 5B RLVR) exposes a wide gap. Our local run reproduces published overall continuous means within $0.28$--$1.24$ points across all three VBVR-Pro models (Table~\ref{tab:scorercomparison}), yet failed videos still average \VBVRAFailureReward{} (VBVR-Pro A14B), \VBVRFiveSFTFailureReward{} (VBVR-Pro 5B SFT), and \VBVRFiveFailureReward{} (VBVR-Pro 5B RLVR) out of $100$. For example, spilling red paint outside the target region on \emph{Venn Triple Intersection} still earns $98.3/100$: any region precision above $85\%$ already receives full credit, off-target edits are diluted across the entire blank canvas, and the preservation multiplier never drops below $0.60$ (Figure~\ref{fig:scoring}a). Zero-shot MiniMax-H3 shows the same inflation, receiving \MHThreeVBVRContMean{} out of $100$ overall (\MHThreeVBVROODContMean{} out-of-domain) while solving only \MHThreeVBVRRate{} of tasks (Table~\ref{tab:scorercomparison}). Across score bins (Figure~\ref{fig:scoring}b), actual solve rates stay at $0.0\%$--$4.2\%$ below $60$ and $16.8\%$ in $[60, 80)$, reach only \ScorerBinEightyHundredRate{} ($\ScorerBinEightyHundredCount{}$) in $[80, 100)$, and stop at \ScorerPerfectSolveRate{} ($\ScorerPerfectSolveCount{}$) even at a perfect $100/100$, leaving \ScorerPerfectFailureRate{} ($55$ of $186$) of full-score videos unsolved. Both reliable evaluation and RLVR reward design therefore require human-validated verifiers that check whether outputs actually obey task rules rather than relying on surface visual cues.

\begin{takeawaybox}
\textbf{Takeaway 2}\quad Post-training hits the same boundary across models, larger SFT datasets, and RLVR. Earlier high out-of-domain scores come from tests within familiar task patterns and loose verifiers, not from models really learning to reason.
\end{takeawaybox}

\section{Conclusion}
\label{sec:conclusion}
Can video generation models really learn to reason? Lacking visual reasoning pretraining, current video models \textbf{cannot really learn to reason} through post-training alone: they replay familiar solution patterns and remain \textbf{visual renderers} rather than visual reasoners. Unlike LLMs, which learn reasoning from massive text and code during pretraining before post-training unlocks that ability, video models pretrained to turn scene descriptions into frames start near zero. After post-training on visual reasoning tasks, SFT and RLVR mainly fit separate, fixed-pace task templates within familiar patterns. They favor static single-step tasks while lagging on multi-step tracking and collapsing under symbol or scale shifts, and across backbones and recipes they drop near zero on rule composition, unseen tasks, and cross-benchmark transfer. Our results suggest that building \textbf{visual reasoners} will likely require \textbf{large-scale pretraining on visual reasoning tasks} that teaches explicit state transitions and step-by-step problem solving rather than scene rendering alone.

\section{Limitations and future work}
\label{sec:limitations}

\textbf{Visual reasoning pretraining and unified multimodal backbones.} Our experiments evaluate open-weights base models ($5$B--$33$B) and post-training ($5$B--$22$B active, up to $27$B total) on video models pretrained to render scene descriptions into frames, without running large-scale visual reasoning pretraining directly (and leaving closed commercial systems untested under controlled post-training). From the pretraining side, recent frontier scaling offers an encouraging signal even within standard video DiT architectures: MAGI-2~\citep{sandai2026magi2} reports early emergent visual reasoning (such as symmetry completion, mazes, and $9\times 9$ Sudoku with external prompt enhancement disabled) on a $480$B total-parameter, $4$T-token pretrained checkpoint before aesthetics-focused post-training makes those behaviors harder to elicit. Turning such early emergence into reliable visual reasoners points to two complementary pretraining directions. First, video pretraining itself can shift from caption-to-video rendering to large-scale problem-to-solution visual reasoning, where models deduce unknown intermediate states and answers from initial scenes, rules, and goals. Second, all tested models pair a video DiT with a frozen text or VLM encoder, which fails to transfer language reasoning into video even with a $32$B VLM encoder in MiniMax-H3. Unified multimodal models that jointly pretrain language reasoning, visual understanding, and video generation in a shared backbone could transfer symbolic reasoning priors more directly into visual state prediction.

\textbf{RLVR with faithful full-video verifiers.} On our $22$B backbone, we run full-DiT SFT and compositional continual SFT, whereas our Stage-2 RLVR analysis relies on an external $5$B checkpoint (VBVR-Pro 5B RLVR) optimized with VBVR-Pro's loose continuous scorer rather than verifiers faithful to task correctness. Because loose rewards grant high credit to static backgrounds and invalid intermediate shortcuts (Section~\ref{sec:metric-inflation}), an important next step is scaling online video RLVR with verifiers that faithfully track valid intermediate progress and true task correctness, both after SFT and once visual reasoning pretraining lifts base models above $0\%$.

\textbf{Test-time compute scaling and autoregressive video DiTs.} Beyond single-pass pass@1 evaluation, our five-seed pass@5 audit shows that repeating independent rollouts at fixed per-sample compute barely moves accuracy on Composition or Cross-Task. Exploring internal test-time compute scaling points to two natural directions once pretraining supplies stronger reasoning priors. In frame space, autoregressive video DiTs that generate frames or chunks causally (rather than denoising a preset frame grid all at once) remain untested here; they naturally support variable-length rollouts with learned stopping, as well as adaptive-length visual chain-of-thought that spends extra intermediate frames on harder problems. In latent space, scaling internal computation before rendering pixels, such as latent reasoning or looped Transformers that recurrently apply shared blocks for deeper state updates, provides a complementary direction to explore.

\section*{Acknowledgments}
We thank MOSI Intelligence for generously providing the GPU cluster and computational infrastructure that enabled large-scale procedural video synthesis, full-DiT post-training, and full-video evaluation in this study. We are especially grateful to Tianyi Liang and colleagues at MOSI Intelligence and the OpenMOSS Team for their valuable support on video generation infrastructure, insightful technical discussions, and constructive feedback throughout the project. We also thank the open-source teams behind LTX-2.3, Wan2.2, MiniMax-H3, and VBVR-Pro for releasing model weights and benchmark resources that enabled our cross-model and cross-benchmark analyses.

\FloatBarrier
\begingroup
\raggedbottom
\fontsize{9.5}{11.75}\selectfont
\setlength{\bibsep}{7.4pt}
\bibliographystyle{unsrtnat}
\bibliography{references}
\endgroup
\clearpage
\appendix
\counterwithin{table}{section}
\counterwithin{figure}{section}
\renewcommand{\thetable}{\thesection\arabic{table}}
\renewcommand{\thefigure}{\thesection\arabic{figure}}
\renewcommand{\theHtable}{app.\thesection.\arabic{table}}
\renewcommand{\theHfigure}{app.\thesection.\arabic{figure}}
\raggedbottom
\renewcommand{\floatpagefraction}{.65}
\setlength{\intextsep}{5.2pt plus 1.5pt minus 1.5pt}

{\setlength{\parskip}{0pt}
{\color{themeblue}\hrule height 1.8pt}
\vskip 2.3mm
{\fontsize{13.5}{16.0}\selectfont\bfseries\color{themeblue} Appendix}\par
\vskip 2.1mm
{\color{themeblue}\hrule height 0.7pt}
\vskip 2.6mm
{\small\color{ink!75}Appendix tables and figures are numbered by section (e.g., Table~\ref{tab:groupfamilies}, Figure~\ref{fig:clock}).\par}
\vskip 1.6mm
\startcontents[appendix]
\titlecontents{section}[1.5em]
  {\addvspace{8.8pt}\small\bfseries\color{themeblue}}
  {\contentslabel[\thecontentslabel]{1.5em}}
  {\hspace*{-1.5em}}
  {\hfill{\normalfont\small\bfseries\color{ink}\contentspage}}
\titlecontents{subsection}[3.75em]
  {\addvspace{3.0pt}\small\color{themeblue}}
  {\contentslabel[\thecontentslabel]{2.25em}}
  {\hspace*{-2.25em}}
  {\hspace{0.5em}{\color{ink!65}\titlerule*[0.55pc]{.}}\hspace{0.5em}{\normalfont\small\color{ink}\contentspage}}
\printcontents[appendix]{}{1}{\setcounter{tocdepth}{2}}
\vskip 4.2mm
{\color{themeblue!40}\hrule height 0.5pt}
\vskip 1.6mm
\par}

\section{Benchmark design and task breakdown}
\label{app:tasks}

\subsection{In-Domain task families and level quotas}
Table~\ref{tab:groupfamilies} breaks down the $246$ In-Domain tasks across the $11$ task families and two task groups (Section~\ref{sec:framework}). Geometry, Graph Theory, In-Context Learning, and Constraint Grid consist mainly of Single-Step Group tasks that mark a fixed spatial answer or grid completion. In contrast, Spatial Navigation, Rearrangement Game, Next State Prediction, Dynamics Game, Board Game, and Physics consist mainly of Multi-Step Group tasks requiring sequential state updates, while Spatial 3D splits evenly between static view or cross-section tasks and sequential folding or 3D rotation tasks.

\begin{table}[!ht]
\caption{\textbf{In-Domain Task Counts by Family and Group.} Group membership is determined by each task's rules and required visual execution.}
\label{tab:groupfamilies}
\centering\small
\input{generated/group_family_table.tex}
\end{table}

In-Domain and Text Prompt Paraphrase cover all $246$ tasks. Family quotas for Vision Prompt Paraphrase ($33$ tasks), Extrapolation ($52$ tasks: $29$ Scale and $23$ Mechanism), Composition ($34$ tasks), and Cross-Task ($33$ tasks) are allocated proportionally to the $246$ In-Domain family counts via largest-remainder rounding, with at least one task per family. Each VideoGym task contributes five test questions from disjoint random seeds, weighting all tasks equally. In Vision Prompt Paraphrase, each question pairs one-to-one with an In-Domain question: the problem structure, rules, and answer stay identical, while visual symbols are redrawn with matching prompt updates. In Composition, two or three rules taught only in separate In-Domain tasks are chained serially or combined jointly in one task, so valid solutions must obey all combined rules. In Cross-Task, each task introduces a new rule and solving objective within the same $11$ problem categories without pairing to any In-Domain task.

\subsection{Prompt structure and paired paraphrase example}
Every VideoGym prompt $P$ follows a fixed three-part structure: an \emph{Input Image} section defining visual elements and coordinates, a \emph{Rule} section specifying legal moves and acceptance criteria, and a \emph{Required Output} section describing the target solution animation alongside uniform video-integrity constraints (opening/closing holds, static background, and no teleportation, duplication, or hard cuts). Table~\ref{tab:promptexample} illustrates this template on the paired \emph{Square Maze} instance shown in Figure~\ref{fig:prompt-paraphrase}a.

\begin{table}[!ht]
\caption{\textbf{Paired Prompt Example on \emph{Square Maze} (Figure~\ref{fig:prompt-paraphrase}a).} Excerpts from the exact prompts $P$ used on the same maze grid; all three levels end with the identical video-integrity constraints described above.}
\label{tab:promptexample}
\centering\footnotesize
\begin{tabularx}{\linewidth}{>{\raggedright\arraybackslash}p{2.25cm}>{\raggedright\arraybackslash}X}
\toprule
Level & Prompt Excerpt ($P$) \\
\midrule
In-Domain & \textbf{Input Image:} ``The input image shows a square maze of white walkable cells and dark slate wall cells. The upper-left red square is the start and the lower-right red square is the goal\dots'' \textbf{Rule:} ``Move one cell at a time between side-adjacent white cells: up, down, left, or right, with no diagonal moves, no moves through dark slate cells, and no moves off the grid\dots'' \textbf{Required Output:} ``Starting from the unchanged input scene, draw one thick red square-cornered route step by step through the centres of the visited white cells until it reaches the goal\dots'' \\
\addlinespace[2pt]
Text Prompt Paraphrase & \textbf{Input Image:} ``A square grid maze is presented, composed of white walkable cells and dark slate wall cells. The start point is marked by a red square in the upper-left corner, while the goal is indicated by a red square in the lower-right corner\dots'' \textbf{Rule:} ``Navigation proceeds one cell at a time between side-adjacent white cells, allowing moves up, down, left, or right. Diagonal moves are prohibited\dots'' \textbf{Required Output:} ``Beginning with the unaltered input scene, render a thick red route with square corners step by step, passing through the centers of the visited white cells\dots'' \\
\addlinespace[2pt]
Vision Prompt Paraphrase & \textbf{Input Image:} ``The input image shows a transit diagram of diamond stations joined by double rails\dots Each station is one walkable position. A rail joins exactly two side-adjacent positions; blank positions are walls.'' \textbf{Rule:} ``Move one cell at a time between stations joined by a rail: up, down, left, or right, with no diagonal moves, no moves through blank non-station positions\dots'' \textbf{Required Output:} ``Starting from the unchanged input scene, draw one thick red square-cornered route step by step through the centres of the visited stations until it reaches the goal\dots'' \\
\bottomrule
\end{tabularx}
\end{table}

\subsection{VBVR-Pro Bench split classification}
VBVR-Pro Bench~\citep{xu2026vbvr} contains $100$ tasks ($500$ questions: $50$ in-domain and $50$ out-of-domain tasks relative to VBVR-Pro's $250$ training tasks), dividing into $67$ Single-Step Group tasks ($335$ questions) and $33$ Multi-Step Group tasks ($165$ questions). Relative to VBVR-Pro's $250$ training tasks, its $50$ out-of-domain tasks classify into $5$ Vision Prompt Paraphrase tasks ($n=25$), $39$ Extrapolation tasks ($n=195$), $4$ Composition tasks ($n=20$), and $2$ Cross-Task tasks ($n=10$). Because VBVR-Pro defines out-of-domain splits at the task level rather than pairing individual test questions or parameter ranges against training tasks, its $5$ Vision Prompt Paraphrase tasks change visual symbols without paired in-domain questions. Likewise, its $39$ Extrapolation tasks alter scale, boundary conditions, or task constraints at the task level without requiring every individual question to exceed training parameter ranges.

\FloatBarrier
\section{Post-training and inference configurations}
\label{app:recipe}

\subsection{Training data and post-training setup}
Generating $1{,}000$ reference videos per In-Domain task ($246{,}000$ total) and excluding $22$ held-out validation instances and $94$ duplicate initial images yields the $245{,}884$ training instances in VideoGym-Train. Table~\ref{tab:training} summarizes the full-DiT SFT setup used to train VideoGym-LTX-2.3 from the official LTX-2.3 base model (\texttt{ltx-2.3-22b-dev})~\citep{ltx2026}. To match LTX-2.3's native pretraining grid, each $16\,$FPS, $512\times 512$ reference video is centered on a $768\times 512$ canvas with symmetric $128$-px horizontal padding. Temporally, frames are expanded from $16\,$FPS to $24\,$FPS via nearest-neighbor frame holds into $28$ $8k+1$ frame buckets ($25$--$241$ frames), holding the final frame as needed so every source frame is preserved.

For compositional continual SFT in Section~\ref{sec:composition} (\emph{$+$ Comp-SFT}; Appendix~\ref{app:compsft}), we synthesize $8{,}800$ new reference videos ($800$ per task) across $11$ Composition tasks in five families (Geometry, In-Context Learning, Graph Theory, Spatial Navigation, and Dynamics Game) using random seeds disjoint from all evaluation sets. Mixing these $8{,}800$ videos at a $1{:}2$ ratio with $17{,}600$ VideoGym-Train replay videos ($26{,}400$ per epoch), we continue full-DiT SFT from VideoGym-LTX-2.3 (epoch $10$) for $3$ epochs ($2{,}475$ steps, batch size $32$, learning rate $10^{-5}$ linearly decayed to $10^{-6}$ after $50$ warmup steps) under the remaining settings of Table~\ref{tab:training}.

For external comparison~\citep{xu2026vbvr}, we evaluate VBVR-Pro's strongest open model, VBVR-Pro-Wan2.2-I2V-A14B (hereafter VBVR-Pro A14B, trained from Wan2.2-I2V-A14B~\citep{wan2025wan22}), alongside its matched $5$B Stage-1 SFT and Stage-2 RLVR checkpoints trained from Wan2.2-TI2V-5B~\citep{wan2025wan22}: VBVR-Pro-Wan2.2-TI2V-5B (hereafter VBVR-Pro 5B SFT) and VBVR-Pro-Wan2.2-TI2V-5B-RLVR (hereafter VBVR-Pro 5B RLVR). All three apply rank-32 LoRA SFT (merged into complete weights) on the same $1.25$M videos ($16\,$FPS, $512\times 512$) across $250$ tasks; VBVR-Pro 5B RLVR then applies DanceGRPO~\citep{xue2025dancegrpo} RLVR with Coefficients-Preserving Sampling (CPS, $\eta=0.7$)~\citep{wang2025coefficients} from VBVR-Pro 5B SFT on $50$K instances across $50$ of those tasks.

\begin{table}[!ht]
\caption{\textbf{VideoGym-LTX-2.3 Post-Training Configuration.}}
\label{tab:training}\centering\small
\begin{tabularx}{\linewidth}{l>{\raggedright\arraybackslash}X}\toprule Setting & Value\\\midrule
Optimization & AdamW; learning rate $10^{-5}$ linearly decayed to $10^{-6}$ over $76{,}840$ steps\\
Batch \& Horizon & $32$ H200 GPUs ($1$ video/GPU, batch size $32$); $10$ epochs ($7{,}684$ steps/epoch, $\approx 48$\,h)\\
Precision \& System & BF16; gradient norm clipping $1.0$; gradient checkpointing; FSDP; seed $42$\\
Canvas \& Buckets & $768\times 512$ ($512\times 512$ active + $128$-px side padding); $24\,$FPS; $8k+1$ buckets ($25$--$241$f)\\
Conditioning Mode & First-frame ($p=1$); frozen Gemma~3, connectors, Video VAE; no audio loss or prompt rewriting\\
\bottomrule\end{tabularx}
\end{table}

\subsection{Inference and video delivery pipeline}
Table~\ref{tab:sampling} lists the inference settings for all locally generated videos across the four base and four post-trained models, using each release's official sampler and guidance on identical inputs and verifiers (Table~\ref{tab:officialbase} evaluates published VBVR-Pro Bench base videos~\citep{xu2026vbvr}). All outputs are delivered at $16\,$FPS and $512\times 512$:
\begin{itemize}
\item \textbf{LTX-2.3 and VideoGym-LTX-2.3.} Each rollout generates at $24\,$FPS on the padded $768\times 512$ canvas using the smallest $8k+1$ bucket covering the target duration (at least $25$ frames, e.g., $129$ native frames for $81$-frame Fixed Length). Delivery then center-crops the active $512\times 512$ region and samples exact target frame positions back at $16\,$FPS via nearest-neighbor indexing ($\lfloor t \cdot 24/16 + 0.5 \rfloor$). Because this indexing is the exact inverse of the training hold map and drops only trailing bucket-padding frames, it preserves every target frame without interpolation blur.
\item \textbf{Wan2.2-based models.} Both base and VBVR-Pro Wan2.2 models generate natively at $16\,$FPS and $512\times 512$ in the smallest covering $4k+1$ bucket, trimming trailing padding frames to match the target frame count.
\item \textbf{MiniMax-H3.} Each Reference Length rollout runs the open-weights FL2VA Diffusers pipeline~\citep{minimax2026h3} ($33$B CFG-distilled Omni-Transformer conditioned on Qwen3-VL-32B, without cloud \texttt{H3-Context-IR} prompt rewriting) at $24\,$FPS using the smallest $17n+5$ frame bucket in $[124, 345]$ covering the target duration, then resamples frames uniformly to the target frame count and $512\times 512$ resolution at $16\,$FPS.
\end{itemize}

\begin{table}[!ht]
\caption{\textbf{Inference Configurations across All Eight Evaluated Models.} Locally generated single-sample (pass@1) videos from $(I_0, P)$ at $512\times 512$ and $16\,$FPS without prompt rewriting. LTX-2.3 models apply spatiotemporal guidance (STG $1.0$, block $28$) and guidance rescale $0.7$; VBVR-Pro 5B SFT and MiniMax-H3 use Reference Length.}
\label{tab:sampling}
\centering\footnotesize
{\setlength{\tabcolsep}{4.6pt}\begin{tabular}{lrrrrr}\toprule
Setting & \begin{tabular}[b]{@{}r@{}}LTX-2.3 \&\\VideoGym-LTX-2.3\end{tabular} & \begin{tabular}[b]{@{}r@{}}Wan2.2-I2V-A14B \&\\VBVR-Pro A14B\end{tabular} & \begin{tabular}[b]{@{}r@{}}Wan2.2-TI2V-5B \&\\VBVR-Pro 5B SFT\end{tabular} & VBVR-Pro 5B RLVR & MiniMax-H3\\\midrule
Steps / Sampler & 30 / Euler & 50 / UniPC & 50 / UniPC & 30 / CPS ($\eta=0.7$) & 50 / Flow Euler\\
CFG Scale / Seed & 3.0 / seed 10 & 5.0 / seed 42 & 5.0 / seed 42 & 1.0 / seed 0 & Distilled / seed 42\\
Negative Prompt & Empty & Official default & Official default & N/A (CFG 1.0) & N/A (distilled)\\
Native / Scoring FPS & 24 / 16 & 16 / 16 & 16 / 16 & 16 / 16 & 24 / 16\\
\bottomrule\end{tabular}}
\end{table}

\FloatBarrier
\section{Verifier validation and audit of VBVR-Pro's loose scorer}
\label{app:audit}

\subsection{VideoGym verifier validation}
Following Section~\ref{sec:verification}, each VideoGym verifier enforces clean $512\times 512$, $16\,$FPS decoding and initial-frame preservation, checks frame-by-frame scene consistency and task rules across intermediate transitions, and verifies goal satisfaction in the final state. Comparing final-state pass rate against full-video pass rate isolates videos that reach a valid ending through invalid intermediate steps (Table~\ref{tab:diagnostics}).

Every VideoGym verifier is first tested on constructed positive test videos (reference and alternative valid solutions) and negative test videos (static initial frames, corrupted final states, and rule-violating intermediate transitions). Across all five distinct verifier suites (In-Domain, shared with Text Prompt Paraphrase on the exact same $1{,}230$ questions; Vision Prompt Paraphrase; Extrapolation; Composition; and Cross-Task), all \ControlTotal{} test videos (\ControlPositiveTotal{} positive and \ControlNegativeTotal{} negative) achieve $100\%$ accuracy (Table~\ref{tab:controls}).

To validate accuracy on real model outputs, we sample $400$ videos uniformly without replacement from the $13{,}350$ primary post-trained model videos on VideoGym-Test (VideoGym-LTX-2.3, VBVR-Pro A14B, and VBVR-Pro 5B RLVR across $3{,}220$ Reference Length questions and $1{,}230$ Fixed Length In-Domain questions). Across all human audits in this appendix, the authors act as blinded annotators (with no external crowdworkers or human subjects), inspecting $I_0$, $P$, the reference video, and every decoded frame with verifier outputs hidden; disagreements are resolved via blinded second review and frame-level final review. Blinded human--verifier agreement reaches \Agreement{} ($95\%$ CI: \AgreementInterval{}; Table~\ref{tab:confusion}), with a false acceptance rate (FAR) of \FAR{} and false rejection rate (FRR) of \FRR{}. Per-model agreement is $97.90\%$ on VideoGym-LTX-2.3 ($n=143$), $98.36\%$ on VBVR-Pro A14B ($n=122$), and $100.00\%$ on VBVR-Pro 5B RLVR ($n=135$).

\begin{table}[!ht]
\caption{\textbf{Constructed Test Videos across VideoGym Verifiers.} Text Prompt Paraphrase shares In-Domain questions and verifiers; all \ControlTotal{} verdicts match ground truth ($100\%$).}
\label{tab:controls}
\centering\small
{\setlength{\tabcolsep}{9pt}\begin{tabular}{lrrr}\toprule Verifier Suite & Positive & Negative & Total\\\midrule
In-Domain \& Text Prompt Paraphrase & 1,230 & 1,968 & 3,198\\
Vision Prompt Paraphrase & 165 & 395 & 560\\
Extrapolation & 270 & 1,290 & 1,560\\
Composition & 202 & 1,370 & 1,572\\
Cross-Task & 185 & 805 & 990\\\midrule
\rowcolor{gray!10}Total & 2,052 & 5,828 & 7,880\\\bottomrule\end{tabular}}
\end{table}

\begin{table}[!ht]
\caption{\textbf{Blinded Human--Verifier Confusion Matrix on VideoGym-Test ($n = 400$).} Sampled uniformly across the $13{,}350$ primary post-trained model videos (VideoGym-LTX-2.3, VBVR-Pro A14B, and VBVR-Pro 5B RLVR).}
\label{tab:confusion}
\centering\small
{\setlength{\tabcolsep}{10pt}\begin{tabular}{lrrr}\toprule Verifier Verdict & Human Pass & Human Fail & Total\\\midrule
Verifier Accepts & 55 & 1 & 56\\
Verifier Rejects & 4 & 340 & 344\\\midrule
\rowcolor{gray!10}Total & 59 & 341 & 400\\\bottomrule\end{tabular}}
\end{table}

\subsection{VBVR-Pro Bench Strict Verifier validation}
\label{app:strictvisual}
Because VBVR-Pro Bench originally provides only a loose $[0, 1]$ continuous scorer rather than an exact correctness checker, we build a dedicated deterministic binary verifier (\emph{Strict Verifier}) covering all $100$ benchmark tasks under the same verification criteria as VideoGym-Test. On $1{,}000$ control videos ($500$ upstream reference videos and $500$ static-input negatives), the Strict Verifier reaches $100\%$ accuracy, accepting all $499$ valid reference solutions while rejecting $1$ known-flawed upstream reference (\texttt{O-62\_gravity\_physics}, instance \texttt{00003}) and all $500$ static inputs.

We further sample \StrictAuditSampled{} generated videos uniformly without replacement from the \StrictAuditPopulation{} primary post-trained videos on VBVR-Pro Bench (VideoGym-LTX-2.3, VBVR-Pro A14B, and VBVR-Pro 5B RLVR $\times$ $2$ duration settings $\times$ $500$ questions). Authors independently label them with verifier outputs hidden (\StrictAuditOverlapRate{} inter-annotator agreement on an $18$-video overlap) before blinded final review. Excluding one ill-posed VBVR-Pro Bench question (whose initial image already displays hollow outlines despite asking to convert filled shapes into hollow outlines) leaves $119$ valid videos. Blinded human--verifier agreement reaches \StrictAuditFinalRate{} (\StrictAuditBothPass{} joint passes and \StrictAuditBothFail{} joint failures out of $119$; $95\%$ CI: \StrictAuditFinalInterval{}), with FAR \StrictAuditFARRate{} and FRR \StrictAuditFRRRate{}. Split by duration, agreement is \StrictAuditRefRate{} ($n=\StrictAuditRefTotal{}$, zero errors) under Reference Length (used in all Cross-Benchmark evaluations) and \StrictAuditFixedRate{} ($n=\StrictAuditFixedTotal{}$) under Fixed Length.

\subsection{Why VBVR-Pro's loose continuous scorer diverges from actual correctness}
\label{app:scorecritique}
Building on Section~\ref{sec:metric-inflation} (Figure~\ref{fig:scoring}), Tables~\ref{tab:scorercomparison}--\ref{tab:highscorefailures} quantify how VBVR-Pro's official continuous scorer~\citep{xu2026vbvr} ($[0, 1]$, scaled to $0$--$100$) diverges from actual task solve rates (measured by our human-validated VBVR-Pro Strict Verifier) on identical Reference Length VBVR-Pro Bench videos. Our local evaluation reproduces published overall continuous means within $0.28$ points for VBVR-Pro A14B, $1.24$ points for VBVR-Pro 5B SFT, and $0.62$ points for VBVR-Pro 5B RLVR. Across the $1{,}500$ videos from the three primary post-trained models (VideoGym-LTX-2.3, VBVR-Pro A14B, and VBVR-Pro 5B RLVR), solved videos average higher continuous scores than unsolved videos ($\ScorerCorrectMean{}$ vs.\ $\ScorerIncorrectMean{}$ across \ScorerIncorrectCount{} unsolved videos). However, continuous scores still align poorly with actual correctness across disjoint score intervals (Table~\ref{tab:highscorefailures}): actual solve rates stay at \ScorerBinZeroFortyRate{} in $[0, 40)$ and \ScorerBinFortyEightyRate{} in $[40, 80)$, reach only \ScorerBinEightyHundredRate{} ($\ScorerBinEightyHundredCount{}$) in $[80, 100)$, and stop at \ScorerPerfectSolveRate{} ($\ScorerPerfectSolveCount{}$) even among videos awarded a perfect $100/100$ (leaving \ScorerPerfectFailureRate{}, $55$ of $186$, unsolved). Moreover, among $\ScorerPairCount{}$ cross-model video pairs on the same question where one model solves the task and another fails, $\ScorerPairDisagree{}$ receive inverted or tied continuous scores.

\begin{table}[!ht]
\caption{\textbf{VBVR-Pro Official Continuous Scorer vs.\ Actual Solve Rate on VBVR-Pro Bench.} Evaluated on the exact same Reference Length videos ($500$ per model) across all four post-trained models and zero-shot MiniMax-H3 (Base); in-domain (ID) and out-of-domain (OOD) follow VBVR-Pro Bench splits (both Cross-Benchmark for VideoGym-LTX-2.3 and zero-shot for MiniMax-H3). ``Reported Cont.'' cites~\citet{xu2026vbvr} (rescaled from $[0, 1]$ to $0$--$100$); ``Evaluated Cont.'' runs VBVR-Pro's official continuous scorer ($0$--$100$ scale); ``Actual Solve Rate'' is measured by our human-validated VBVR-Pro Strict Verifier (matching Table~\ref{tab:cross}); ``Cont.\ on Unsolved'' averages continuous scores over unsolved videos.}
\label{tab:scorercomparison}
\centering\small
\input{generated/continuous_comparison_table.tex}
\end{table}

A continuous verifier is completely sound if its score faithfully reflects valid task progress and true correctness; VBVR-Pro's official scorer fails this requirement because three loose design choices let non-solving signals dominate, so unsolved videos still average \VBVRAFailureReward{} (VBVR-Pro A14B), \VBVRFiveSFTFailureReward{} (VBVR-Pro 5B SFT), \VBVRFiveFailureReward{} (VBVR-Pro 5B RLVR), \VBVRLTXFailureReward{} (VideoGym-LTX-2.3), and \MHThreeVBVRFailureReward{} (zero-shot MiniMax-H3) out of $100$:
\begin{enumerate}
\item \textbf{Heavy weights on preservation, layout, and partial-match sub-terms.} Preservation, alignment, and partial-match terms grant high scores even when the core task fails. Skipping one of two required stages in \emph{Color-Then-Scale} still scores $70/100$ ($40/100$ from foreground and background preservation alone). Leaving circles unsorted with an extra circle in out-of-domain \emph{Circle Size Sort} earns $84.7/100$, because template matching scores order only on matched reference circles while a $0.60$-floored consistency multiplier still awards $0.5$ foreground credit for one extra circle. Similarly, leaving one of two shape groups unsorted in \emph{Stable Sort} still scores at least $80/100$ ($60\%$ of arrangement weight goes to horizontal alignment and shape grouping, plus averaged group order).
\item \textbf{End-state credit and non-zero multiplicative floors.} In \emph{Bookshelf Insertion}, reaching the target arrangement while violating the required sequential insertion order ($0$ process score) still earns $62.5/100$ from end-state placement and consistency terms. In \emph{Key--Door Navigation}, multiplicative factors retain non-zero floors even when the key is never collected ($0.55$) or walls are crossed repeatedly ($0.64$).
\item \textbf{Missing process gates and wide pixel tolerances.} Several task evaluators inspect only the final frame, missing intermediate object erasure or duplication (as in \emph{Stable Sort}). Others give full precision credit under loose pixel tolerances while diluting off-target edits across the entire blank canvas. On out-of-domain \emph{Venn Triple Intersection} (Figure~\ref{fig:scoring}a), spilling red paint into an adjacent two-circle region still earns $98.3/100$, because any region precision above $85\%$ gets full credit and whole-canvas preservation never drops below a $0.60$ floor. Likewise, a $15\%$ foreground pixel-difference tolerance lets VBVR-Pro 5B RLVR leave an unremoved pink square in \emph{Majority Color} or VBVR-Pro A14B erase an extra purple circle in \emph{Object Subtraction} while still receiving $100.0/100$.
\end{enumerate}

\begin{table}[!ht]
\caption{\textbf{Actual Solve Rate across Disjoint Continuous Score Intervals on VBVR-Pro Bench.} Cells report actual solve rate (solved / total videos) within each mutually exclusive interval of VBVR-Pro's official continuous score ($0$--$100$ scale) across the $1{,}500$ Reference Length videos from the three primary post-trained models ($500$ per model).}
\label{tab:highscorefailures}
\centering\small
\input{generated/scorer_failure_table.tex}
\end{table}

\FloatBarrier
\section{Complete experimental results}
\label{app:checkpoints}

\subsection{Cross-model and Cross-Benchmark results}
Tables~\ref{tab:complete}--\ref{tab:vbvrgroups} report complete model-by-level results across VideoGym-Test and VBVR-Pro Bench. On VideoGym-Test (Table~\ref{tab:complete}), LTX-2.3, Wan2.2-I2V-A14B, and Wan2.2-TI2V-5B score $0.00\%$ across every split, MiniMax-H3 reaches at most \MHThreeVideoGymMaxRate{} (\MHThreeVideoGymOverallRate{} overall), and VBVR-Pro A14B, 5B SFT, and 5B RLVR reach at most $3.64\%$ under Cross-Benchmark transfer.

\begin{table}[!ht]
\caption{\textbf{Complete VideoGym-Test Results for Base and Post-Trained Models: Pass Rate (\%).} Reference Length is used unless Fixed Length is indicated (VBVR-Pro 5B SFT and MiniMax-H3 are evaluated under Reference Length only); $n$ counts questions. Levels are defined relative to VideoGym-Train, so all rows represent Cross-Benchmark transfer for the three VBVR-Pro models and zero-shot evaluation for base models.}
\label{tab:complete}
\centering
\input{generated/complete_results_table.tex}
\end{table}

On VBVR-Pro Bench (Tables~\ref{tab:cross}--\ref{tab:vbvrgroups}), Extrapolation accounts for \VBVRAExtrapolationShare{} ($\VBVRAExtrapolationCount{}$ of $\VBVRAOODCount{}$), \VBVRFiveSFTExtrapolationShare{} ($\VBVRFiveSFTExtrapolationCount{}$ of $\VBVRFiveSFTOODCount{}$), and \VBVRFiveExtrapolationShare{} ($\VBVRFiveExtrapolationCount{}$ of $\VBVRFiveOODCount{}$) of out-of-domain passes for VBVR-Pro A14B, 5B SFT, and 5B RLVR, while all three models and zero-shot MiniMax-H3 score $0.00\%$ on Composition and Cross-Task (Table~\ref{tab:cross}); officially published videos for the three matched base models reach at most \BaseCrossMaxRate{} (Table~\ref{tab:officialbase}). All evaluated models also remain stronger on the Single-Step Group than on the Multi-Step Group (Table~\ref{tab:vbvrgroups}): \VBVRASingleRate{} vs.\ \VBVRAMultiRate{} overall for VBVR-Pro A14B, \VBVRFiveSFTSingleRate{} vs.\ \VBVRFiveSFTMultiRate{} for VBVR-Pro 5B SFT, \VBVRFiveSingleRate{} vs.\ \VBVRFiveMultiRate{} for VBVR-Pro 5B RLVR, and \MHThreeVBVRSingleRate{} vs.\ \MHThreeVBVRMultiRate{} for MiniMax-H3.

\begin{table}[!ht]
\caption{\textbf{VBVR-Pro Bench under Full-Video Verification: Pass Rate (\%).} Reference Length is used. The $50$ out-of-domain tasks ($n=250$) are classified relative to VBVR-Pro's $250$ training tasks ($^\dagger$unpaired visual variants without paired in-domain questions; Appendix~\ref{app:tasks}).}
\label{tab:cross}
\centering\small
\input{generated/cross_table.tex}
\end{table}

\begin{table}[!ht]
\caption{\textbf{Published Base-Model Videos~\citep{xu2026vbvr} on VBVR-Pro Bench: Pass Rate (\%).} Evaluated under full-video verification across VBVR-Pro Bench in-domain (ID, $n=250$), out-of-domain (OOD, $n=250$), and Total ($n=500$).}
\label{tab:officialbase}
\centering\small
\input{generated/official_base_table.tex}
\end{table}

\begin{table}[!ht]
\caption{\textbf{VBVR-Pro Bench by Task Group and Split: Pass Rate (\%).} Reference Length across $67$ Single-Step Group ($n=335$) and $33$ Multi-Step Group ($n=165$) tasks; in-domain (ID) and out-of-domain (OOD) follow VBVR-Pro Bench splits.}
\label{tab:vbvrgroups}
\centering\small
\input{generated/vbvr_group_table.tex}
\end{table}

\FloatBarrier
\subsection{In-Domain polarization, duration sensitivity, and training dynamics}
Tables~\ref{tab:polarization}--\ref{tab:families} break down VideoGym-LTX-2.3 (epoch $10$, Reference Length) by In-Domain task score and across the $11$ task families. Within In-Domain, task performance is strongly bimodal (Table~\ref{tab:polarization}): $53.03\%$ ($70$ of $132$) of Single-Step Group tasks solve all five test questions, whereas only $18.42\%$ ($21$ of $114$) of Multi-Step Group tasks reach $100\%$ and $39.47\%$ ($45$ of $114$) remain at $0\%$. Across the $11$ families (Table~\ref{tab:families}), Vision Prompt Paraphrase passes concentrate in Geometry, Graph Theory, and In-Context Learning, while Extrapolation passes concentrate in Geometry and Graph Theory (Constraint Grid, though $100\%$ Single-Step Group, scores $0\%$ on both levels, and In-Context Learning scores $0/20$ on Extrapolation). In contrast, predominantly Multi-Step Group families (Spatial Navigation, Rearrangement Game, Next State Prediction, Dynamics Game, and Board Game) score $0\%$ on both levels (with Physics scoring $1/5$ on Extrapolation as the sole exception), while $10$ of the $11$ families score $0\%$ on Composition and $10$ of $11$ on Cross-Task ($9$ of $11$ on both).

\begin{table}[!ht]
\caption{\textbf{In-Domain Task Score Polarization by Group.} Tasks grouped by how many of their five test questions pass for VideoGym-LTX-2.3 under Reference Length.}
\label{tab:polarization}
\centering\small
\input{generated/polarization_table.tex}
\end{table}

\begin{table}[!ht]
\caption{\textbf{Family-Level Passes / Questions for VideoGym-LTX-2.3.} Epoch 10 under Reference Length across all 11 task families.}
\label{tab:families}
\centering\footnotesize
\input{generated/family_table.tex}
\end{table}

\begin{figure}[!ht]\centering\includegraphics[width=\linewidth]{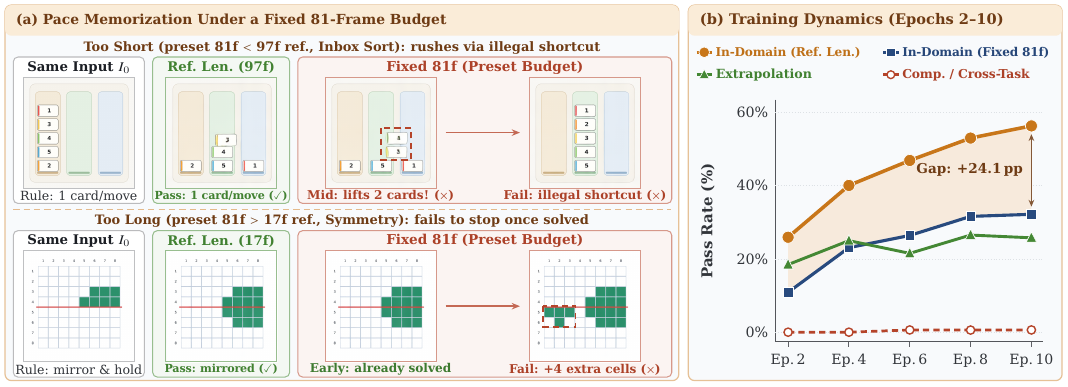}\caption{\captionClock}\label{fig:clock}\end{figure}

\textbf{Duration sensitivity under Fixed Length.} Figure~\ref{fig:clock}a illustrates why memorizing training-video pace breaks Fixed Length ($81$-frame) execution in both directions even though $81$ frames suffices to solve every task legally (Section~\ref{sec:results}). When $81$ frames is shorter than the reference trajectory, the model takes illegal shortcuts rather than stepping faster; when $81$ frames is longer, it finishes early and keeps modifying the solved scene rather than holding still, collapsing \DurationCollapseTasks{} solved tasks from $100\%$ to $0\%$.

\textbf{Training dynamics across epochs 2--10.} Figure~\ref{fig:clock}b and Tables~\ref{tab:checkpoints}--\ref{tab:pairedcurve} track intermediate checkpoints to rule out late-epoch overfitting (Section~\ref{sec:epochs}). Across epochs $2$--$10$, In-Domain and Text Prompt Paraphrase climb steadily, Extrapolation plateaus after epoch $4$, and Composition and Cross-Task stay at $\le 1$ pass throughout. Meanwhile, longer SFT deepens pace dependence without closing visual-symbol gaps: the overall Reference-vs.-Fixed In-Domain gap expands from $15.0$ to $24.1$ percentage points (pp), driven by a more than fivefold rise in the Multi-Step Group (\MultiStepEarlyDurationGap{} to \MultiStepFinalDurationGap{}\,pp, as the Fixed/Reference ratio drops from $59.7\%$ to $36.0\%$). On the paired Vision Prompt Paraphrase subset ($n=165$; Table~\ref{tab:pairedcurve}), redrawn accuracy and matched In-Domain accuracy roughly double together ($15.15\%$ to $28.48\%$, entirely in the Single-Step Group, vs.\ $29.70\%$ to $60.61\%$); because retention stays flat at $44\%$--$51\%$ rather than improving, the net gap widens from $-14.55$ to $-32.12$\,pp.

\begin{table}[!ht]
\caption{\textbf{Pass Counts across VideoGym-LTX-2.3 Training Checkpoints.} Reference Length is used unless Fixed Length is indicated. On the Multi-Step Group ($n=570$), Reference Length and Fixed Length pass rates rise from \MultiStepEarlyGTRate{} and \MultiStepEarlyFixedRate{} at epoch 2 to \MultiStepFinalGTRate{} and \MultiStepFinalFixedRate{} at epoch 10.}
\label{tab:checkpoints}
\centering\small
\input{generated/checkpoint_table.tex}
\end{table}

\begin{table}[!ht]
\caption{\textbf{Widening of the Paired Vision Prompt Paraphrase Gap across Checkpoints.} VideoGym-LTX-2.3 on the exact same $n=165$ paired questions under Reference Length.}
\label{tab:pairedcurve}
\centering\small
\input{generated/multimodal_paired_checkpoint_table.tex}
\end{table}

\textbf{Process-rejection diagnostics.} Comparing final-state passes against full-video passes on VideoGym-Test at epoch $10$ (Table~\ref{tab:diagnostics}) shows how joint full-video denoising jumps toward plausible target endings via illegal intermediate shortcuts when sequence length mismatches or templates conflict: invalid intermediate steps account for $21.07\%$ of final-state passes under Reference Length In-Domain, $44.23\%$ under Fixed Length In-Domain, $45.97\%$ on Extrapolation, and $94.74\%$ ($18$ of $19$) on Composition. Blinded human inspection of all $18$ rejected Composition final-state passes in the main benchmark and all $\NTwentyCompInvalidNum{}$ ($\NTwentyCompInvalidShare{}$) in the $20$-question-per-task expansion (Appendix~\ref{app:n20}) confirms that $100\%$ contain genuine intermediate rule violations, with zero false rejections.

\begin{table}[!ht]
\caption{\textbf{Final-State vs.\ Full-Video Passes for VideoGym-LTX-2.3.} Epoch 10 under Reference Length unless Fixed Length is indicated. Process-Rejected counts videos that pass final-state checks yet fail full-video process checks; Rejected Share is its fraction of Final-State Pass.}
\label{tab:diagnostics}
\centering\small
\input{generated/diagnostic_table.tex}
\end{table}

\FloatBarrier
\subsection{Prompt Paraphrase and Extrapolation comparisons}
Comparing each generalization level directly against its matched In-Domain source tasks (Tables~\ref{tab:paraphrase}--\ref{tab:extrapolation}) confirms that accuracy drops do not stem from weak source performance. Under Prompt Paraphrase on the $33$ matched tasks ($n = 165$; Table~\ref{tab:paraphrase}), Text Prompt Paraphrase holds steady ($60.00\%$ vs.\ $60.61\%$), whereas Vision Prompt Paraphrase collapses the Multi-Step Group from $44.29\%$ to $0.00\%$ while retaining $65.22\%$ of solved Single-Step Group questions (Figure~\ref{fig:prompt-paraphrase}).

\begin{table}[!ht]
\caption{\textbf{Prompt Paraphrase on Matched Tasks: Pass Rate (\%).} VideoGym-LTX-2.3 on the same 33 tasks ($n = 165$: $19$ Single-Step Group with $n = 95$, $14$ Multi-Step Group with $n = 70$) under Reference Length. Vision Retention is the share of solved In-Domain questions retained under Vision Prompt Paraphrase.}
\label{tab:paraphrase}
\centering\small
\input{generated/paraphrase_table.tex}
\end{table}

\begin{figure}[!ht]\centering\includegraphics[width=\linewidth]{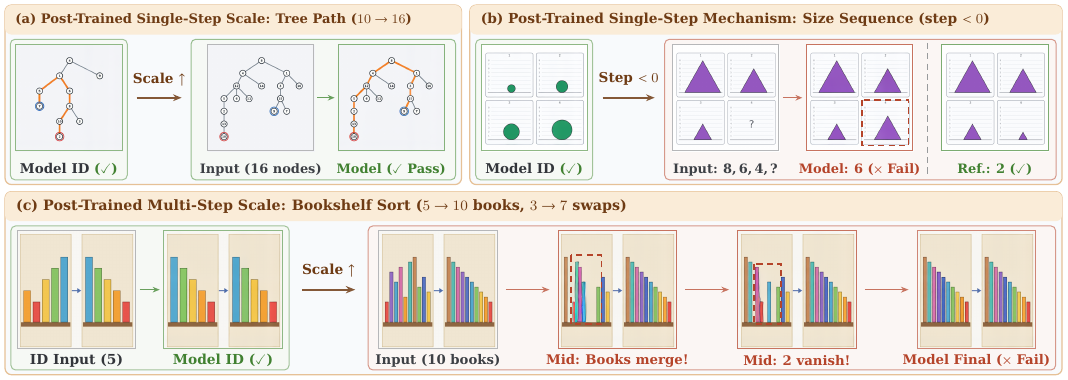}\caption{\captionTrajectories}\label{fig:trajectories}\end{figure}

Table~\ref{tab:projection} summarizes matched Source $\rightarrow$ Target drops across Prompt Paraphrase, Extrapolation, and Composition, and Table~\ref{tab:extrapolation} separates Scale from Mechanism Extrapolation by source mastery. In the Multi-Step Group, Scale Extrapolation drops from $45.00\%$ to $0.00\%$, including every Multi-Step Group source task solved at $100\%$ accuracy. Even restricting Extrapolation to source tasks reaching $\ge 80\%$ accuracy drops the Single-Step Group from \SingleStepMasteredExtrapSourceRate{} to \SingleStepMasteredExtrapRate{} (\SingleStepMasteredExtrapTasks{} tasks) and the Multi-Step Group from \MultiStepMasteredExtrapSourceRate{} to \MultiStepMasteredExtrapRate{} (\MultiStepMasteredExtrapTasks{} tasks). For Composition, accuracy falls to $0.6\%$ across both groups against the independent-rule baseline $\prod_i p_i = 60.8\%$ (computed by multiplying component-task In-Domain accuracies per task and averaging across all $34$ tasks). Figure~\ref{fig:trajectories} shows representative Extrapolation rollouts.

\begin{table}[!ht]
\caption{\textbf{Matched Source-Task Comparisons for VideoGym-LTX-2.3.} Reference Length; cells report Source $\rightarrow$ Target pass rate (percentage-point change, computed from unrounded pass rates). Vision Prompt Paraphrase and Extrapolation compare against their exact In-Domain source tasks; Composition compares against $\prod_i p_i$, the product of component-task In-Domain accuracies averaged across target tasks. Both sides follow the target task's group (one Scale task, \emph{Ray Reflection}, moves from the Single-Step Group to the Multi-Step Group under four-mirror reflection).}
\label{tab:projection}
\centering\small
\input{generated/projection_table.tex}
\end{table}

\begin{table}[!ht]
\caption{\textbf{Scale and Mechanism Extrapolation by Group and Source In-Domain Accuracy: Pass Rate (\%).} VideoGym-LTX-2.3 under Reference Length. Source Subset selects either all matched source tasks or those solved at $100\%$ In-Domain accuracy (both Source and Extrap.\ follow the target task's group; no Multi-Step Group Mechanism source reaches $100\%$, and the two $80\%$ tasks drop to $20.00\%$).}
\label{tab:extrapolation}
\centering\small
\input{generated/extrapolation_table.tex}
\end{table}

\FloatBarrier
\subsection{Expanded 20-question-per-task, pass@5, and passing-video audits}
\label{app:n20}
Our main benchmark evaluates five questions per task. To rule out small-sample noise (such as a source task reaching $100\%$ by chance or rare out-of-domain hits fluctuating), we expand evaluation fourfold to $20$ questions per task for VideoGym-LTX-2.3 (epoch $10$, Reference Length; Tables~\ref{tab:n20}--\ref{tab:n20matched}). This expansion covers Extrapolation ($52$ tasks), Composition ($34$ tasks), Cross-Task ($33$ tasks), and all \NTwentyMatchedIDTasks{} unique matched In-Domain source tasks ($52$ Extrapolation sources and $38$ Composition source tasks, with $17$ shared). Every main finding holds: matched In-Domain pass rates stay stable between the original $5$ and added $15$ questions ($64.11\%$ vs.\ $60.37\%$), Multi-Step Group Extrapolation remains $0.00\%$ ($n=80$) on $100\%$-solved sources, Composition stays at \NTwentyCompRate{} overall (\NTwentyCompMatchedPerfectRate{} when every component task reaches $100\%$), and Cross-Task adds zero new passes (\NTwentyCrossRate{} overall, $32$ of $33$ tasks at $0\%$).

\begin{table}[!ht]
\caption{\textbf{Expanded 20-Question-per-Task Results for VideoGym-LTX-2.3.} Epoch 10 under Reference Length. Orig.\ retains the $5$-question-per-task test split; Added evaluates $15$ new questions per task. Group columns follow each evaluated task's group (\emph{Ray Reflection} is in the Single-Step Group In-Domain and the Multi-Step Group under four-mirror Extrapolation, shifting denominators from $520/520$ to $500/540$).}
\label{tab:n20}
\centering
\input{generated/n20_scaling_table.tex}
\end{table}

\begin{table}[!ht]
\caption{\textbf{Matched Source-Task Comparisons at 20 Questions per Task for VideoGym-LTX-2.3.} Task Subset stratifies evaluation by $20$-question In-Domain accuracy on matched source or component tasks; for Composition, every component task must meet the threshold. $^\dagger$Across the $38$ unique In-Domain component tasks combined in Composition, overall accuracy is \NTwentyCompMatchedIDRate{} (\NTwentyCompMatchedIDCount{}), and $\prod_i p_i$ averages the product of component-task $20$-question In-Domain accuracies across target tasks.}
\label{tab:n20matched}
\centering\footnotesize
\input{generated/n20_matched_table.tex}
\end{table}

Across the $680$ expanded Composition videos, $\NTwentyCompFinalStateCount{}$ reach a valid final state: $\NTwentyCompInvalidNum{}$ fail full-video process verification ($100\%$ confirmed wrong by blinded human audit) and only $9$ pass ($7$ of which come from the two Multi-Step Group tasks where every component task reaches $100\%$, accounting for the entire $7/40 = 17.50\%$ cell in Tables~\ref{tab:composition} and~\ref{tab:n20matched}, while $7$ of the other $8$ such tasks score $0/140$ and $1$ scores $1/20$). Frame-by-frame inspection of all $9$ Composition passes and the lone Cross-Task pass (Table~\ref{tab:n20audit}) groups every passing video into three non-generalizing patterns:
\begin{itemize}
\item \textbf{Narrow layout alignment or bypassed rules (7 of 9 Composition passes).} On \emph{Conveyor Belt + Bridge Drop} (\texttt{bridge\_conveyor}), all five passes occur when the conveyor happens to point downward along the familiar bridging direction ($5$ of $7$ downward vs.\ $0$ of $13$ rightward, upward, or leftward). On \emph{Bridge Drop + Arrow Gate} (\texttt{bridge\_arrow}), both passes follow shortest bridge paths that never enter the arrow-constrained cell, leaving the second rule untriggered.
\item \textbf{Isolated single-question hits (2 of 9 Composition passes).} On \emph{Polygon Side Step + Color Cycle} (\texttt{polygon\_color}), all $20$ videos draw an octagon, yet $19$ copy card $2$ or card $3$ instead of cycling back to card $1$. A controlled test pair confirms unstable color copying rather than period-$3$ cycling: changing only card $3$'s color (irrelevant under period-$3$ cycling) flips the output octagon from orange to green even though card $1$ (and thus the required period-$3$ answer) stays green in both inputs. On \emph{N-Queens + Star Battle} (\texttt{queens\_regions}), one $6\times 6$ board lands in the intersection of both rules as an isolated $1/20$ hit.
\item \textbf{Center-cell visual shortcut (1 of 660 Cross-Task videos).} Every question in \emph{Half-Plane Intersection} (\texttt{halfplane\_\allowbreak intersection}) samples a non-empty feasible region covering the canvas center. The lone pass outlines that central cell by replaying a trained boundary-outlining template without reading half-plane directions, while all other $19$ questions (and all $640$ questions across the remaining $32$ Cross-Task tasks) fail.
\end{itemize}

\begin{table}[!ht]
\caption{\textbf{Inspection of All VideoGym-LTX-2.3 Passing Videos on Expanded Composition ($9$ of $680$) and Cross-Task ($1$ of $660$).} Frame-by-frame inspection alongside $20$-question In-Domain accuracy on each component task (SS / MS: Single-Step Group / Multi-Step Group).}
\label{tab:n20audit}\centering\footnotesize
\input{generated/n20_pass_audit_table.tex}
\end{table}

To verify that near-zero scores beyond familiar task patterns do not stem from single-seed sampling variance either, we evaluate VideoGym-LTX-2.3 (epoch $10$, Reference Length) across five independent generation seeds (seeds $10$--$14$, $1{,}675$ full videos across all $170$ Composition and $165$ Cross-Task questions; Table~\ref{tab:pass5}), where pass@5 counts the fraction of questions solved by at least one of the five seeds ($n=k=5$) and mean pass@1 averages the single-sample pass rate across all five seeds. Expanding the sampling budget fivefold leaves Composition mean pass@1 at \PassFiveCompMeanOneRate{} ($\PassFiveCompMeanOneCount{}$) and lifts the full-video pass rate only from \CompositionRate{} ($1/170$, seed-$10$) to \PassFiveCompRate{} ($\PassFiveCompCount{}$, pass@5), leaving $\PassFiveCompZeroTasks{}$ of $34$ tasks ($\PassFiveCompZeroShare{}$) completely unsolved across all $25$ trials per task and final-state pass@5 at \PassFiveCompFinalRate{}. On Cross-Task, all four added seeds score $0/165$ (\PassFiveCrossNewCount{}), yielding a five-seed mean pass@1 of \PassFiveCrossMeanOneRate{} ($\PassFiveCrossMeanOneCount{}$) and keeping pass@5 unchanged from seed-$10$ at \PassFiveCrossRate{} ($\PassFiveCrossZeroTasks{}$ of $33$ tasks at $0\%$). Frame-by-frame inspection of all three passing questions across all $1{,}675$ videos confirms zero new solved tasks beyond Table~\ref{tab:n20audit}: \emph{Bridge Drop} $+$ \emph{Arrow Gate} (passing on seeds $10, 12, 13, 14$) bypasses the arrow gate along a shortest bridge path, \emph{Polygon Side Step} $+$ \emph{Color Cycle} (the sole added pass, on seeds $11, 13, 14$) is the same $1/20$ task above, and \emph{Half-Plane Intersection} passes on seed $10$ alone.

\begin{table}[!ht]
\caption{\textbf{Five-Seed pass@5 Audit on Composition and Cross-Task for VideoGym-LTX-2.3.} Epoch $10$ under Reference Length across five independent seeds ($10$--$14$, $1{,}675$ videos total). Seeds $10$--$14$ list single-seed full-video pass counts; Seed-$10$ reports our main single-seed evaluation, Mean pass@1 is the unbiased five-seed average across all rollouts, and pass@5 counts questions solved by at least one of the five seeds ($n=k=5$). $0\%$ Tasks and Final-State compare seed-$10$ ($s_{10}$) against five-seed pass@5 ($@5$).}
\label{tab:pass5}\centering
\input{generated/pass5_table.tex}
\end{table}

\FloatBarrier
\subsection{Compositional continual SFT breakdown}
\label{app:compsft}
Table~\ref{tab:compsftdetail} lists per-task Reference Length pass counts for compositional continual SFT (\emph{$+$ Comp-SFT}; Section~\ref{sec:composition}, Table~\ref{tab:compsft}). All six non-geometry seen tasks learn valid trajectories ($0/30 \rightarrow \CompSFTSeenNonGeomCount{}$), whereas the five seen geometry tasks skip intermediate construction strokes ($0/25$ pass rate despite $\CompSFTSeenGeomFinalCount{}$, \CompSFTSeenGeomFinalRate{} final-state accuracy). Across the $11$ unseen same-family tasks, passes concentrate in \emph{Polygon Side Step} $+$ \emph{Color Cycle} ($5/5$) and \emph{Bridge Drop} $+$ \emph{Arrow Gate} ($4/5$), while order reversals, three-rule chains, and all $12$ tasks in other families score $0/5$. Unlike seen geometry, the six unseen geometry tasks fail even on final state ($3/30$, $10.00\%$: $2/5$ on \emph{Circle Inversion} $+$ \emph{Midpoint}, $1/5$ on \emph{Projection} $+$ \emph{Point Rotation}, and $0/5$ on the other four).

\begin{table}[!htbp]
\caption{\textbf{Per-Task Compositional Continual SFT Results ($\text{Epoch 10} \rightarrow +\text{Comp-SFT}$).} Reference Length pass counts across all $34$ Composition tasks (ICL: In-Context Learning; Graph: Graph Theory; Nav.: Spatial Navigation; Dyn.: Dynamics Game; Geom.: Geometry).}
\label{tab:compsftdetail}
\centering
\input{generated/comp_sft_detail_table.tex}
\end{table}

\FloatBarrier
\section{Related work and detailed comparison}
\label{app:related}

Recent studies explore zero-shot video reasoning, test-time search across denoising steps, video reasoning benchmarks, and synthetic SFT or RLVR post-training. Many report high scores that seem at odds with our findings. Examining their protocols resolves this apparent conflict: prior suites often rely on built-in prompt expansion, multi-sample or single-frame selection, subsampled VLM judges, or loose scoring metrics, without separating generalization \emph{within familiar task patterns} from generalization \emph{beyond familiar task patterns}. Table~\ref{tab:relatedwork} compares $12$ representative suites side by side, and Appendices~\ref{app:related-zeroshot}--\ref{app:related-rlvr} analyze each line of work in detail.

\begin{table}[!ht]
\caption{\textbf{Comparison of Representative Video Reasoning Benchmarks and Post-Training Suites.} ``Full-Video'' verifies every decoded frame at $16\,$FPS for valid format, intermediate steps, and final state; ``Within'' and ``Beyond'' refer to generalization within and beyond familiar task patterns (Section~\ref{sec:conditions}).}
\label{tab:relatedwork}\centering\footnotesize\renewcommand{\arraystretch}{1.06}
\begin{tabularx}{\linewidth}{>{\raggedright\arraybackslash}p{2.75cm}>{\raggedright\arraybackslash}p{2.35cm}>{\raggedright\arraybackslash}p{4.05cm}>{\raggedright\arraybackslash}X}
\toprule
Suite & Post-Training & Tasks, Test Size \& Scoring & Generalization Design \& Key Limits \\
\midrule
VideoThinkBench~\citep{tong2025thinking} & None (zero-shot) & $4$ vision + $13$ text suites ($4{,}149$ items); programmatic/human vision checks + GPT-4o text/audio judge & Zero-shot only; Wan~2.5 text gains stem from built-in prompt rewriting, while open base scores $0\%$ on text and mazes (mini split).\\\addlinespace[1.8pt]
V-ReasonBench~\citep{luo2025vreasonbench} & None (zero-shot; closed APIs only) & $13$ tasks ($326$ image pairs); pass@5 on last frame (mask, grid, or VLM) & Zero-shot only; pass@5 and last-frame checks cannot verify intermediate trajectories (allowing physically inconsistent transitions).\\\addlinespace[1.8pt]
RULER-Bench~\citep{he2025rulerbench} & None (zero-shot) & $40$ tasks ($622$ items); OpenAI o3 checklist ($0/50/100$ partial credit) & Zero-shot only; non-rule metrics (IF, VC, VF) account for $75\%$ of overall score, while rule coherence stays $<20\%$ on simplified games.\\\addlinespace[1.8pt]
RISE-Video~\citep{liu2026risevideo} & None (zero-shot) & $8$ categories ($467$ items); VLM on $\le 2\,$FPS or last frame + heuristics & Zero-shot only; consistency, physical rationality, and visual quality weight $60\%$ of headline score; open base scores $0.0\%$--$12.2\%$ on Logical Capability.\\\addlinespace[1.8pt]
VIPER~\citep{li2025viper} & None (zero-shot) & $16$ tasks ($309$ items); VLM process + outcome rubric at $1\,$FPS & Zero-shot only; $1\,$FPS subsampling misses sub-second violations (scores drop sharply at $2\,$FPS), and outcome check accepts any goal-hitting frame.\\\addlinespace[1.8pt]
MME-CoF-Pro~\citep{qi2026mmecof} & None (zero-shot) & $16$ categories ($303$ base items, $673$ total queries); VLM every $10$th frame & Zero-shot only; additive step partial credit; text hints lift step scores while hurting consistency (all $7$ models on 4D dynamics), whereas visual hints often hurt 4D step scores.\\
\midrule
VR-Bench~\citep{yang2025vrbench} & LoRA SFT ($5$ separate per-task models) & $5$ maze/Sokoban tasks ($7{,}920$ clips; $\approx 72$ val/texture); tracker path match or endpoint arrival & Maze/Sokoban tasks only; discrete-grid scaling and hardest unseen textures drop to $0.0\%$--$12.5\%$ exact path match, and $15$ of $20$ cross-task pairs score $0\%$ (inflated by endpoint-only arrival).\\\addlinespace[1.8pt]
OpenCoF~\citep{chen2026opencof} & LoRA SFT (+ learnable reasoning tokens) & $40$ train subtasks ($17{,}312$ clips, $81$ frames); VLM judges on $4$ external suites & No internal verifiers or unseen-rule control; external tasks overlap its $40$ subtasks (incl.\ $30$ VBVR tasks) and reward static-scene stability.\\\addlinespace[1.8pt]
VideoRLVR~\citep{zhu2026videorlvr} & SFT + SDE-GRPO RLVR & $3$ train tasks ($30$K clips, $81$ frames; $3$K ID test) + VBVR-OOD continuous score & $6.1\%$ ID Sokoban despite $10$K puzzles; VBVR-OOD omits base and SFT controls and relies on continuous background-preservation credit.\\\addlinespace[1.8pt]
VBVR~\citep{wang2026vbvr} & LoRA SFT & $150$ tasks ($1$M train on $100$ tasks; $50$ ID + $50$ OOD test, $n=500$); continuous $[0,1]$ scorer & Coarse ID/OOD split without Composition, Vision Prompt Paraphrase, or Fixed Length; continuous partial credit rewards static backgrounds.\\\addlinespace[1.8pt]
VBVR-Pro~\citep{xu2026vbvr} & LoRA SFT; 5B SFT + CPS RLVR & $300$ tasks ($1.25$M SFT + $50$K RL; $50$ ID + $50$ OOD test, $n=500$); continuous $[0,1]$ scorer ($0$--$100$ in Sec.~\ref{sec:metric-inflation}) & $69.7\%$ ``Last-Frame'' tasks; $39$ of $50$ OOD tasks are Extrapolation ($4$ Composition, $2$ Cross-Task); non-zero score floors inflate failed videos.\\
\midrule
\rowcolor{gray!10}\textbf{VideoGym (Ours)} & Full-DiT SFT; evaluates ext.\ SFT \& RLVR & $246$ ID + $67$ composed/new-rule tasks, plus $331$ paraphrase/extrap.\ variants ($245{,}884$ train; $3{,}220$ test + $500$ VBVR-Pro); pass@1 Full-Video & Progressive $7$-level split separating Within (paired Text/Vision Prompt Paraphrase, Scale/Mech.\ Extrapolation) from Beyond (matched Composition, Cross-Task, Cross-Benchmark), plus Fixed vs.\ Reference Length.\\
\bottomrule
\end{tabularx}
\end{table}

\subsection{Pretrained video models, zero-shot claims, and test-time mechanisms}
\label{app:related-zeroshot}

\textbf{Pretraining builds visual renderers rather than visual reasoners.} Technical reports explain why open-weights base models lack native reasoning priors. Wan~\citep{wan2025} (extended in Wan2.2~\citep{wan2025wan22}) filters web clips for aesthetics, smooth motion, and high first-frame similarity (for I2V) while dropping crowded scenes, and pairs clips with dense MLLM captions. Likewise, LTX-2~\citep{hacohen2026ltx} (extended in LTX-2.3~\citep{ltx2026}) trains on audio-rich video clips paired with exhaustive factual captions describing all visible actions and sounds from start to finish. Nothing asks the DiT to deduce unknown answers or plan legal intermediate transitions. At inference, Wan uses an external LLM (Qwen2.5-Plus) to expand prompts into scene scripts~\citep{wan2025}, and \citet{hacohen2026ltx} note (their Section~7) that LTX-2 lacks internal reasoning without external LLMs. Both families pair a frozen text encoder (Gemma~3 or umT5-XXL) with a frozen Video VAE and jointly denoise a preset frame grid via full spatiotemporal attention. MiniMax-H3~\citep{minimax2026h3} similarly separates its cloud prompt rewriter (\texttt{H3-Context-IR}) from its open-weights generator ($33$B Omni-Transformer conditioned on Qwen3-VL-32B), which scores only \MHThreeVideoGymOverallRate{} on VideoGym-Test and \MHThreeVBVRRate{} on VBVR-Pro Bench without external rewriting.

\textbf{Zero-shot commercial systems show spatial priors yet stay brittle on multi-step rules.} Early studies examined whether closed commercial video APIs exhibit zero-shot visual reasoning~\citep{wiedemer2025video,tong2025thinking}. \mbox{\citet{wiedemer2025video}} evaluate Veo~2 and Veo~3 using pass@10 and oracle best-frame selection because fixed $8\,$s clips keep editing and corrupting solved grids. Even on a simple random symmetry grid, switching from an instant-reflection prompt to a step-by-step (``one by one'') prompt drops Veo~3 best-frame pass@1 from $68\%$ to $12\%$ ($48\%$ to $32\%$ on shape grids), matching our Single-Step Group vs.\ Multi-Step Group divide while leaving post-training untested. On VideoThinkBench ($4{,}149$ vision and text items), \citet{tong2025thinking} show that closed APIs solve many spatial puzzles zero-shot, yet disabling Wan~2.5's built-in prompt rewriting collapses GSM8K ($78.4\% \rightarrow 0.0\%$), MMLU ($74.1\% \rightarrow 0.0\%$), and MMMU ($47.0\% \rightarrow 2.0\%$). This sharp drop points to server-side LLM rewriting behind closed text gains. Meanwhile, Sora-2 writes unreadable or invalid steps on $43.5\%$ of correctly answered text tasks and drops from $40\%$ on square mazes to $0\%$ on hexagon and circle mazes, while base Wan2.2-TI2V-5B scores $0.0\%$ on all $13$ text suites and mazes on the $750$-item mini test set.

\textbf{Denoising-step analyses reveal joint-frame constraints rather than multi-step reasoning.} Recent mechanistic studies inspect how trajectories emerge across diffusion denoising steps~\citep{wang2026demystifying,newman2026video}. Testing base Wan2.2-14B on 2D mazes, \citet{newman2026video} show that trajectory direction locks in from initial seed noise within the first $10$--$15\%$ of denoising steps. Single-seed accuracy drops from $40.7\%$ on $4\times 4$ grids to $1.8\%$ on $10\times 10$ grids, with $6\%$ on $4$--$5$-step dead-end paths and $0\%$ on $12$-step detours (and on hard mazes the model drags the goal toward the agent or spawns a duplicate agent). Their chained search solves longer mazes only by using an external ground-truth verifier to screen multiple seeds per hop, chaining up to three clips, and truncating at first goal contact so extra edits after reaching the goal go unpenalized. \citet{wang2026demystifying} confirm that video DiTs refine all preset frames jointly rather than frame by frame, yet run their probes and $3$-seed latent ensemble (TFE) mostly on post-trained VBVR LoRA models under VBVR's continuous scorer (scoring $3.2\%$--$13.4\%$ on V-ReasonBench in their Table~2). Evaluating standard prompts directly at pass@1 without seed screening or truncation explains both our $0.00\%$ matched base-model scores (Section~\ref{sec:results}) and our Fixed Length and Multi-Step Group Scale breakdowns (Sections~\ref{sec:results}--\ref{sec:within-shifts}, Figures~\ref{fig:clock} and~\ref{fig:trajectories}).

\subsection{Video reasoning benchmarks, process evaluation, and world-model studies}
\label{app:related-benchmarks}

\textbf{Zero-shot video reasoning benchmarks.} Several benchmarks evaluate pretrained generators on visual puzzles and implicit rules~\citep{luo2025vreasonbench,he2025rulerbench,liu2026risevideo}. RULER-Bench~\citep{he2025rulerbench} and RISE-Video~\citep{liu2026risevideo} both observe weak algorithmic performance in open-weights base models ($6.98\%$--$14.12\%$ rule coherence on simplified games and $0.0\%$--$12.2\%$ accuracy on Logical Capability), consistent with our near-zero base-model results. However, none isolates valid full-video reasoning or post-training generalization:
\begin{itemize}
\item \textbf{V-ReasonBench~\citep{luo2025vreasonbench}} ($13$ tasks, $326$ start--end pairs, closed APIs only) evaluates solely at pass@5 on the final frame and relies on Gemini-2.5-Pro for $6$ of $13$ tasks ($\approx 59\%$ of items), so it cannot verify intermediate trajectories (a limitation its own Section~5.4 documents on exploratory maze wall-crossing and Newton's-cradle shortcuts before excluding those tasks, while included tasks like Block Sliding still exhibit physically inconsistent transitions).
\item \textbf{RULER-Bench~\citep{he2025rulerbench}} ($40$ tasks, $622$ items) grades $6{,}500$ checklist queries via OpenAI o3 ($17.8\%$ human disagreement on rule coherence), awards $50/100$ partial credit, and weights three non-rule metrics (instruction following, visual consistency, and visual fidelity) at $75\%$ of the headline score. Tellingly, having OpenAI o3 inject each sample's ground-truth implicit explanation (expected outcome) into the prompt boosts Sora-2 Hypothesis rule coherence by $+22.0$ points, confirming that supplying the logic in text reduces the video model's job to rendering.
\item \textbf{RISE-Video~\citep{liu2026risevideo}} ($8$ categories, $467$ items) queries \mbox{GPT-5} on subsampled ($\le 2\,$FPS) or final frames and weights consistency, physical rationality, and visual quality at $60\%$ of the overall score, granting $72.1\%$ to near-static Kling~2.6 outputs.
\end{itemize}

\textbf{Process-aware and world-model evaluations on zero-shot models.} Recognizing that final-frame and perceptual metrics inflate scores, three recent works move beyond final-frame checks via process-aware or dual-judge world-model evaluations on zero-shot models~\citep{li2025viper,qi2026mmecof,zhang2026thinking}:
\begin{itemize}
\item \textbf{VIPER~\citep{li2025viper}} ($16$ tasks, $309$ items) uses GPT-5 at $1.0\,$FPS to check both outcome and process, exposing $19.4\%$--$35.8\%$ outcome-hacking (invalid-process shortcut) rates ($7.7\%$--$8.1\%$ overall on Wan2.2 and HunyuanVideo-1.5; $0.0\%$ on Symbolic tasks). Yet its frame-rate ablation drops Veo~3.1 from $28.2\%$ ($0.5\,$FPS) to $20.3\%$ ($1.0\,$FPS) and $15.4\%$ ($2.0\,$FPS), showing that sparse $1.0\,$FPS subsampling misses brief rule violations, while its outcome criterion accepts \emph{any} goal-hitting frame rather than enforcing a stable solved ending.
\item \textbf{MME-CoF-Pro~\citep{qi2026mmecof}} ($16$ categories, $303$ base items across no-hint, text-hint, and $67$ visual-hint queries) grades every $10$th frame ($\approx 2.4$--$3.0\,$FPS) with Gemini-2.5-Flash additive step credit. Visual quality decouples sharply from reasoning (Kling-v2.1 scores $65.1\%$ quality vs.\ $13.8\%$ step accuracy); text hints lift overall step completion on $6$ of $7$ models while hurting consistency across all $7$ models on 4D dynamics (e.g., duplicating objects), whereas visual hints degrade 4D dynamics step scores on $6$ of $7$ models and are often animated as physical strokes.
\item \textbf{\citet{zhang2026thinking}} ($900$ explicit causal perception videos and $600$ implicit continuation clips) find that open-weights base models score $0.7\%$--$1.5\%$ on explicit causal perception yet reach $41.5\%$--$42.5\%$ on Gemini-3-Pro continuation scores via surface pattern copying, while closed audio-visual models answer more accurately in spoken audio than in video pixels.
\end{itemize}

\textbf{From passive physical kinematics to multimodal post-training generalization.} \citet{kang2024world} train $22.5$M--$456$M unimodal DiTs from scratch on three passive 2D kinematic laws ($30$K--$3$M videos) and $70$ four-object PHYRE free-fall templates ($0.6$M--$6$M videos). Scaling model and data size drives in-distribution velocity error near zero, yet fails outside the training parameter range by matching training clips along low-level visual cues ($\text{color} > \text{size} > \text{velocity} > \text{shape}$). Their PHYRE combinatorial split tests held-out object subsets under the \emph{exact same fixed gravity and collision laws} (requiring $60$ of $70$ templates, $6$M videos, and human first-impression grading), leaving open whether post-training $5$B--$22$B multimodal foundation DiTs with explicit language rules yields generalizable reasoning. VideoGym closes both gaps: deterministic $16\,$FPS every-frame verifiers remove VLM noise and subsampling blind spots (Appendix~\ref{app:audit}), expose how post-training amplifies invalid intermediate shortcuts (Appendix~\ref{app:scorecritique}), and cleanly separate same-rule scaling from combining distinct language-specified rules (Composition).

\subsection{SFT and RLVR post-training suites for video reasoning}
\label{app:related-posttraining}

Recent post-training studies report large gains after synthetic SFT or RLVR~\citep{yang2025vrbench,chen2026opencof,zhu2026videorlvr,wang2026vbvr,xu2026vbvr}. Examining their splits, baselines, and metrics shows that none contradicts VideoGym: genuine gains stay within familiar task patterns, while apparent out-of-domain transfer stems from overlapping tasks or loose, endpoint-only scoring.

\textbf{VR-Bench~\citep{yang2025vrbench}.} VR-Bench synthesizes $7{,}920$ clips ($192$ frames normalized to $8\,$s regardless of path length) across five navigation and box-pushing tasks. Wan-R1 trains five \emph{separate} per-task rank-32 LoRA SFT models on Wan2.2-TI2V-5B ($\approx 288$ unique default-texture clips per task repeated $100\times$, without RL), evaluated at pass@1 in its main tables alongside a separate oracle pass@16 test-time scaling study. Inspecting strict pass@1 trajectory exact match (EM) in VR-Bench's own tables, rather than endpoint-only arrival (SR, which ignores walls, traps, and boxes), reproduces our exact boundaries:
\begin{itemize}
\item In-domain Sokoban reaches only $4.2\%$ EM (vs.\ $69.4\%$ endpoint SR).
\item Grid scaling (Easy $\rightarrow$ Medium/Hard) drops discrete-grid EM to $0.0\%$--$12.5\%$ ($0.0\%$ in $5$ of $8$ cells).
\item Redrawn textures (Vision Prompt Paraphrase) drop EM to $0.0\%$--$1.4\%$ on Regular Skin2, Trapfield Skin3, and Sokoban.
\item Across all $20$ off-diagonal cross-task pairs, $15$ score $0.0\%$ EM (including all transfers into Sokoban); apparent cross-maze transfer comes from endpoint-only SR ($88.9\%$ SR vs.\ $1.4\%$ EM when the Regular Maze model reaches the Trapfield goal without following a valid trap-free path).
\end{itemize}

\textbf{OpenCoF~\citep{chen2026opencof}.} OpenCoF curates OpenCoF-17K ($17{,}312$ fixed $81$-frame clips across $40$ subtasks, of which $50.5\%$ come from $1{,}000$ VR-Bench mazes and $7{,}750$ clips across $30$ VBVR tasks). It applies rank-32 LoRA SFT on Wan2.2-I2V-A14B ($2$ epochs for Wan-CoF, or $5$ epochs with $16$ learnable reasoning tokens, without a matched $5$-epoch token-free baseline or internal verifiers). All four external VLM-judged benchmarks overlap its $40$ training subtasks (chess, Sudoku, geometry, tangrams, cube nets, track physics, mazes, and VBVR), and gains stem largely from static-camera preservation: on MME-CoF, Visual Stability rises $+0.47$--$+0.81$ while Instruction Alignment stays at $0.26$--$0.34$ out of $4.0$; on RULER-Bench, Vision Instruction Following stays $0.0$; and on VIPER process-and-outcome checks, accuracy stays at $7.5\%$--$8.8\%$ ($0.0\%$ on Symbolic tasks).

\textbf{VideoRLVR~\citep{zhu2026videorlvr}.} VideoRLVR fine-tunes Wan2.2-TI2V-5B (without LoRA) on three tasks (Maze, FlowFree, and Sokoban; $10{,}000$ fixed $81$-frame clips per task). Because base Wan2.2-TI2V-5B scores $0.0\%$ across all three tasks and sparse binary RL stalls on low-success-rate tasks (FlowFree stays at $2.4\%$--$2.5\%$), it uses a $5$-epoch SFT cold-start followed by $1$-epoch SDE-GRPO with KL regularization, early-step updates ($10$ of $20$ denoising steps), and dense partial rewards. Even in-domain with $10{,}000$ training puzzles per task, process-verified Sokoban reaches only $6.1\%$ (FlowFree $7.9\%$), while external Wan-R1 and VBVR-Wan2.2 both score $0.0\%$ on Sokoban (VideoRLVR's Table~1). Its sole out-of-domain test (VBVR-OOD: $60.2/100$, including $62.0$ on Knowledge despite training only on Maze, FlowFree, and Sokoban) omits its own base and SFT checkpoints, compares against CogVideoX1.5 ($26.2$), and uses VBVR's continuous scorer, which rewards static puzzle backgrounds even on failed videos (Appendix~\ref{app:scorecritique}).

\textbf{VBVR~\citep{wang2026vbvr} and VBVR-Pro~\citep{xu2026vbvr}.} VBVR builds a $150$-task suite ($1$M clips on $100$ training tasks; rank-32 LoRA SFT saturating after $200$K--$300$K clips with ``controllability-first'' background preservation). VBVR-Pro scales this to $300$ tasks ($1.25$M SFT clips across $250$ training tasks plus $50$K RL instances across $50$ of them; LoRA SFT across video DiTs plus DanceGRPO + CPS RLVR on Wan2.2-TI2V-5B). VBVR-Pro also documents VLM-judge drift ($54.6\%$--$92.8\%$ at temperature $0$) and VLM-judge instability (unpenalized background-color drift during RLVLM), and its public checkpoints enable our cross-suite tests. Three design differences explain why their continuous scores look optimistic while VideoGym exposes a sharp gap:
\begin{enumerate}
\item \textbf{Single-step dominance and coarse out-of-domain splits.} In VBVR-Pro, $69.7\%$ ($209$ of $300$) of tasks are ``Last-Frame'' tasks ($67$ of $100$ in VBVR-Pro Bench fall in our Single-Step Group). Classifying VBVR-Pro Bench's $50$ out-of-domain tasks against its $250$ training tasks shows that $39$ ($78\%$) are Extrapolation and $5$ are unpaired visual variants, leaving only $4$ Composition and $2$ Cross-Task tasks (Appendix~\ref{app:tasks}). Moreover, VBVR-Pro's prompt-rephrasing and image-flip counterfactuals (their Section~4.2) test only the interleaved text--image model SenseNova-U1 without redrawing visual symbols, missing the $0.00\%$ Multi-Step Group collapse under paired Vision Prompt Paraphrase on video DiTs (Section~\ref{sec:within-shifts}).
\item \textbf{Reference Length evaluation only.} Neither suite contrasts Reference Length against deployment Fixed Length ($81$ frames), missing pace memorization, post-solution over-editing, and the widening Multi-Step Group duration gap across epochs (Sections~\ref{sec:results} and~\ref{sec:epochs}; Figure~\ref{fig:clock}).
\item \textbf{Non-zero partial-credit floors and overlapping external tasks.} Both suites map features to $[0,1]$ (scaled to $0$--$100$ in Section~\ref{sec:metric-inflation}) using weighted sums (and, in VBVR-Pro, multiplicative factors with non-zero floors, e.g., retaining a $0.55$ key factor without collecting the key and a $0.64$ wall factor after $\ge 4$ wall collisions in key--door navigation), inflating full-video failures to high average scores (Section~\ref{sec:metric-inflation}, Appendix~\ref{app:scorecritique}). Similarly, VBVR-Pro's external benchmark gains rely on VLM or pass@5 metrics and overlapping trained tasks (Sudoku, communicating vessels, symmetry, and square/hexagon mazes), while unseen-rule subsets in its own tables (VideoThinkBench ARC-AGI-2, Circle Maze, and BabyVision Visual Tracking) stay at $0.00\%$. Under full-video verification, all VBVR-Pro models concentrate nearly all out-of-domain passes in Extrapolation and score $0.00\%$ on Composition and Cross-Task (Table~\ref{tab:transfer}, Appendix~\ref{app:checkpoints}).
\end{enumerate}

\subsection{Why post-training unlocks reasoning in LLMs yet replays patterns in video models}
\label{app:related-rlvr}

Comparing LLM and VLM reinforcement learning~\citep{guo2025deepseek,tong2025gamerl,yue2025does} with flow-matching visual RL~\citep{xue2025dancegrpo,wang2025coefficients} clarifies why current SFT and RLVR do not turn pretrained video models into visual reasoners. In LLMs, DeepSeek-R1-Zero~\citep{guo2025deepseek} succeeds directly from DeepSeek-V3-Base because $14.8$T pretraining tokens rich in math, code, and reasoning traces already build broad reasoning priors ($15.6\%$ initial AIME~2024 pass@1 before RL). Even though standard autoregressive LLMs still suffer from surface shortcuts, error compounding on deep multi-hop tasks, and logical traps~\citep{dziri2023faith,zhao2024mathtrap}, open-ended step-by-step text generation allows RL-trained and test-time reasoning models to decompose problems, verify intermediate steps, and partially recover~\citep{guo2025deepseek,zhao2024mathtrap}. Even in the supplementary analyses of \citet{guo2025deepseek}, pure RL struggles on weaker $7$B and $16$B base models and, at $32$B, still trails SFT distillation on AIME~2024 pass@1 ($47.0\%$ vs.\ $72.6\%$). Similarly, Game-RL~\citep{tong2025gamerl} transfers across unseen games in VLMs because verifiable rewards elicit priors already embedded in the pretrained language backbone. Across math, code, and VLM tasks (and six RLVR algorithms on math: PPO, GRPO, Reinforce++, RLOO, ReMax, and DAPO), \citet{yue2025does} show that RLVR lifts pass@1 while shrinking or failing to expand large-$k$ pass@$k$ coverage: it concentrates sampling probability onto valid trajectories \emph{the starting model can already generate}, rather than creating reasoning absent from pretraining.

In visual generation, DanceGRPO~\citep{xue2025dancegrpo} turns deterministic Rectified Flow ODEs into reverse SDEs (requiring shared initial noise across group rollouts for stability), and CPS~\citep{wang2025coefficients} preserves target noise variance without adding excess noise. Both evaluate visual quality, alignment, motion, or image-rendering rewards (e.g., HPS, PickScore, VideoAlign, GenEval, and OCR) where base models already succeed often enough to provide learning signal. \citet{xue2025dancegrpo} further note that image-to-video RL mainly optimizes motion quality while visual fidelity and alignment stay constrained by the input image, and observe in text-to-image RLHF that different seeds converge toward similar outputs. On video reasoning, pretrained video DiTs instead start near $0\%$ pass@1 (severe reward sparsity) and denoise a preset frame grid jointly in $30$--$50$ fixed steps, rather than executing and verifying rules step by step with variable-length generation. Stage-1 SFT thus supplies task competence from scratch by memorizing separate task templates at training-video pace, and Stage-2 RLVR (DanceGRPO + CPS in VBVR-Pro 5B RLVR, or SDE-GRPO in VideoRLVR) mainly sharpens sampling probability within those templates. Both SFT and RLVR thus improve accuracy within familiar patterns while collapsing on Composition, Cross-Task, and Cross-Benchmark transfer, pointing toward \textbf{visual reasoning pretraining} (Section~\ref{sec:conclusion}).
\end{document}

%% file: generated/metrics.tex
\newcommand{\FAR}{0.29\%}
\newcommand{\FRR}{6.78\%}
\newcommand{\Agreement}{98.75\%}
\newcommand{\AgreementInterval}{97.11\%--99.46\%}

\newcommand{\ControlPositiveTotal}{2{,}052}
\newcommand{\ControlNegativeTotal}{5{,}828}
\newcommand{\ControlTotal}{7{,}880}

\newcommand{\BaseVideoGymMaxRate}{1.22\%}
\newcommand{\BaseAllCrossMaxRate}{5.00\%}

\newcommand{\SingleStepTaskShare}{53.66\%}
\newcommand{\SingleStepIDTasks}{132}
\newcommand{\SingleStepIDRate}{70.45\%}
\newcommand{\SingleStepVisionRate}{49.47\%}
\newcommand{\SingleStepExtrapRate}{52.00\%}
\newcommand{\MultiStepTaskShare}{46.34\%}
\newcommand{\MultiStepIDTasks}{114}
\newcommand{\MultiStepIDRate}{40.00\%}

\newcommand{\MultiStepExtrapRate}{1.48\%}
\newcommand{\MultiStepVisionTasks}{14}
\newcommand{\MultiStepZeroRate}{39.47\%}
\newcommand{\SingleStepMasteredExtrapTasks}{21}
\newcommand{\SingleStepMasteredExtrapSourceRate}{97.14\%}
\newcommand{\SingleStepMasteredExtrapRate}{61.90\%}
\newcommand{\MultiStepMasteredExtrapTasks}{9}
\newcommand{\MultiStepMasteredExtrapSourceRate}{91.11\%}
\newcommand{\MultiStepMasteredExtrapRate}{4.44\%}
\newcommand{\MultiStepEarlyGTRate}{12.63\%}
\newcommand{\MultiStepEarlyFixedRate}{7.54\%}
\newcommand{\MultiStepEarlyDurationGap}{5.09}
\newcommand{\MultiStepFinalGTRate}{40.00\%}
\newcommand{\MultiStepFinalFixedRate}{14.39\%}
\newcommand{\MultiStepFinalDurationGap}{25.61}

\newcommand{\SingleStepVisionRetention}{65.22\%}

\newcommand{\ScaleMasteredSingleRate}{80.00\%}

%% file: generated/manuscript_metrics.tex
\newcommand{\BaseCrossMaxRate}{1.00\%}

\newcommand{\BaseFixedMaxLastFrameRate}{0.57\%}
\newcommand{\MHThreeVideoGymOverallRate}{0.84\%}
\newcommand{\MHThreeVideoGymMaxRate}{1.22\%}
\newcommand{\MHThreeIDRate}{0.89\%}
\newcommand{\MHThreeIDSingleRate}{1.67\%}
\newcommand{\MHThreeIDMultiRate}{0.00\%}

\newcommand{\MHThreeVBVRRate}{5.00\%}
\newcommand{\MHThreeVBVRSingleRate}{7.46\%}
\newcommand{\MHThreeVBVRMultiRate}{0.00\%}
\newcommand{\MHThreeVBVRContMean}{37.52}
\newcommand{\MHThreeVBVROODContMean}{40.81}
\newcommand{\MHThreeVBVRFailureReward}{35.22}
\newcommand{\IDRate}{56.34\%}
\newcommand{\TextRate}{52.60\%}
\newcommand{\MultimodalRate}{28.48\%}
\newcommand{\ExtrapolationRate}{25.77\%}
\newcommand{\CompositionRate}{0.59\%}
\newcommand{\CrossTaskRate}{0.61\%}

\newcommand{\FixedRate}{32.20\%}

\newcommand{\IDInvalidShare}{21.07\%}
\newcommand{\FixedInvalidShare}{44.23\%}
\newcommand{\DurationCollapseTasks}{17}

\newcommand{\TextRetention}{90.76\%}
\newcommand{\MultimodalSourceRate}{60.61\%}
\newcommand{\CompComponentMeanRate}{70.10\%}
\newcommand{\PerfectSourceRate}{1.67\%}

\newcommand{\MechMasteredSingleRate}{55.00\%}

\newcommand{\CompInvalidShare}{94.74\%}
\newcommand{\CrossTaskLastFrameRate}{0.61\%}
\newcommand{\VBVRAIDRate}{48.80\%}

\newcommand{\VBVRAExtrapolationCount}{57}
\newcommand{\VBVRAOODCount}{62}
\newcommand{\VBVRAExtrapolationShare}{91.94\%}

\newcommand{\VBVRASingleRate}{41.19\%}
\newcommand{\VBVRAMultiRate}{27.88\%}
\newcommand{\VBVRFiveSFTIDRate}{19.20\%}

\newcommand{\VBVRFiveSFTExtrapRate}{6.67\%}
\newcommand{\VBVRFiveSFTExtrapolationCount}{13}
\newcommand{\VBVRFiveSFTOODCount}{13}
\newcommand{\VBVRFiveSFTExtrapolationShare}{100.00\%}

\newcommand{\VBVRFiveSFTSingleRate}{14.33\%}
\newcommand{\VBVRFiveSFTMultiRate}{7.88\%}
\newcommand{\VBVRFiveIDRate}{30.80\%}

\newcommand{\VBVRFiveExtrapRate}{14.36\%}
\newcommand{\VBVRFiveExtrapolationCount}{28}
\newcommand{\VBVRFiveOODCount}{29}
\newcommand{\VBVRFiveExtrapolationShare}{96.55\%}

\newcommand{\VBVRFiveSingleRate}{24.48\%}
\newcommand{\VBVRFiveMultiRate}{14.55\%}
\newcommand{\VBVRFiveSFTTransferRate}{0.68\%}
\newcommand{\VBVRFiveTransferRate}{0.99\%}
\newcommand{\VBVRATransferRate}{1.77\%}
\newcommand{\CrossBenchmarkRange}{0.68\%--4.60\%}
\newcommand{\VBVRLTXRate}{4.60\%}
\newcommand{\VBVRLTXFailureReward}{24.45}
\newcommand{\VBVRAFailureReward}{51.50}
\newcommand{\VBVRFiveSFTFailureReward}{41.93}
\newcommand{\VBVRFiveFailureReward}{44.26}
\newcommand{\NTwentyMatchedIDTasks}{73}
\newcommand{\NTwentyCompRate}{1.32\%}

\newcommand{\NTwentyCrossRate}{0.15\%}

\newcommand{\NTwentyCrossNewCount}{0/495}
\newcommand{\NTwentyCompFinalStateCount}{79}
\newcommand{\NTwentyCompInvalidNum}{70}

\newcommand{\NTwentyCompInvalidShare}{88.61\%}

\newcommand{\NTwentyCompMatchedIDRate}{62.89\%}
\newcommand{\NTwentyCompMatchedIDCount}{478/760}
\newcommand{\NTwentyCompMatchedPerfectRate}{4.00\%}

\newcommand{\PassFiveCompMeanOneRate}{0.82\%}
\newcommand{\PassFiveCompMeanOneCount}{7/850}
\newcommand{\PassFiveCompRate}{1.18\%}
\newcommand{\PassFiveCompCount}{2/170}
\newcommand{\PassFiveCompZeroTasks}{32}
\newcommand{\PassFiveCompZeroShare}{94.12\%}
\newcommand{\PassFiveCompFinalRate}{11.76\%}
\newcommand{\PassFiveCrossMeanOneRate}{0.12\%}
\newcommand{\PassFiveCrossMeanOneCount}{1/825}
\newcommand{\PassFiveCrossRate}{0.61\%}

\newcommand{\PassFiveCrossZeroTasks}{32}

\newcommand{\PassFiveCrossNewCount}{0/660}
\newcommand{\CompSFTIDRate}{56.67\%}

\newcommand{\CompSFTSeenRate}{45.45\%}

\newcommand{\CompSFTSeenNonGeomRate}{83.33\%}
\newcommand{\CompSFTSeenNonGeomCount}{25/30}
\newcommand{\CompSFTSeenGeomFinalRate}{92.00\%}
\newcommand{\CompSFTSeenGeomFinalCount}{23/25}

\newcommand{\CompSFTSameFamUnseenRate}{18.18\%}
\newcommand{\CompSFTSameFamUnseenCount}{10/55}

\newcommand{\CompSFTSameFamRestCount}{1/45}

%% file: generated/scorer_metrics.tex
\newcommand{\ScorerIncorrectCount}{1,187}
\newcommand{\ScorerCorrectMean}{91.89}
\newcommand{\ScorerIncorrectMean}{38.23}
\newcommand{\ScorerPairCount}{406}
\newcommand{\ScorerPairDisagree}{46}
\newcommand{\ScorerBinZeroFortyRate}{1.30\%}
\newcommand{\ScorerBinFortyEightyRate}{10.58\%}
\newcommand{\ScorerBinEightyHundredRate}{42.90\%}
\newcommand{\ScorerBinEightyHundredCount}{142/331}
\newcommand{\ScorerPerfectSolveRate}{70.43\%}
\newcommand{\ScorerPerfectSolveCount}{131/186}

\newcommand{\ScorerPerfectFailureRate}{29.57\%}

%% file: generated/strict_audit_metrics.tex
\newcommand{\StrictAuditPopulation}{3,000}
\newcommand{\StrictAuditSampled}{120}
\newcommand{\StrictAuditBothPass}{27}
\newcommand{\StrictAuditBothFail}{89}

\newcommand{\StrictAuditFinalRate}{97.48\%}
\newcommand{\StrictAuditFinalInterval}{92.85\%--99.14\%}

\newcommand{\StrictAuditOverlapRate}{94.44\%}

\newcommand{\StrictAuditFARRate}{2.20\%}

\newcommand{\StrictAuditFRRRate}{3.57\%}

\newcommand{\StrictAuditRefTotal}{59}
\newcommand{\StrictAuditRefRate}{100.00\%}

\newcommand{\StrictAuditFixedTotal}{60}
\newcommand{\StrictAuditFixedRate}{95.00\%}

%% file: captions.tex
\newcommand{\captionGeneralization}{\textbf{VideoGym Overview and Main Results.} \textbf{(Top)} Given an initial image $I_0$ and rules, a model generates a full solution video across seven generalization levels spanning \emph{within} and \emph{beyond} familiar task patterns (Section~\ref{sec:conditions}, Table~\ref{tab:conditions}). \textbf{(Bottom)} Full-video pass rates of post-trained VideoGym-LTX-2.3 versus four base models (dashed max: $\le \BaseVideoGymMaxRate{}$ on VideoGym-Test, $\le \BaseAllCrossMaxRate{}$ on VBVR-Pro Bench), reported \emph{Overall} and by visual-execution group (\emph{Single-Step Group} vs.\ \emph{Multi-Step Group}; Section~\ref{sec:indomain}, Figure~\ref{fig:tasks}) under \emph{Reference Length} (matching each reference video's frame count; Section~\ref{sec:verification}). Within familiar patterns, post-training mainly helps the Single-Step Group while the Multi-Step Group drops near $0\%$ under redrawn symbols and extrapolation; beyond familiar patterns, both groups collapse near $0\%$.}
\newcommand{\captionTasks}{\textbf{Representative In-Domain Tasks in VideoGym.} Each column shows the input image $I_0$ (top) and two ground-truth reference keyframes (mid-video and solved final state). \textbf{Single-Step Group (left)} marks one fixed answer on an unchanging scene: \emph{N-Queens} places one non-attacking queen per open row, and \emph{Eulerian Trail} traces every edge once from the green start node to the red goal node. \textbf{Multi-Step Group (right)} executes sequential state updates where each move alters the scene for the next: \emph{Sokoban} moves the yellow agent to push the brown box onto the green target, \emph{Rush Hour} slides blocking cars along their axes so the red car exits right, and \emph{Cube Net Folding} folds five pip-marked flaps upward one crease at a time above the blue base into a closed cube.}
\newcommand{\captionClock}{\textbf{Pace Memorization Under Fixed Length and Training Dynamics Across Epochs 2--10.} Evaluation of post-trained VideoGym-LTX-2.3 on VideoGym-Test. \textbf{(a) Pace memorization under a fixed $81$-frame budget.} Although $81$ frames suffices to complete every task legally by stepping faster or holding the solved state still, paired rollouts on the exact same input $I_0$ fail in both directions compared with each problem's reference frame count (\emph{Reference Length}): when $81$ frames is shorter than training pace (\emph{Inbox Priority Sort}: move one top card per step to stack $5 \rightarrow 1$), the model rushes via an illegal two-card move; when $81$ frames is longer (\emph{Symmetry Completion}: reflect green cells across the red axis and hold still), it finishes early and then over-edits four extra cells. \textbf{(b) Training dynamics across epochs 2--10.} Across intermediate checkpoints, no generalization level peaks early and degrades later, ruling out late-epoch overfitting: In-Domain accuracy rises steadily under both Reference Length and Fixed Length (while the gap between them widens from $15.0$ to $24.1\,$pp as the model fits training pace), Extrapolation plateaus after epoch $4$, and Composition and Cross-Task stay near $0\%$ throughout.}
\newcommand{\captionPromptParaphrase}{\textbf{Post-Trained Rollouts under Prompt Paraphrase: Text Robustness vs.\ Visual Symbol Dependence.} Rollouts from post-trained VideoGym-LTX-2.3 under Reference Length on one-to-one matched problems. \textbf{(a)} Multi-Step Group (\emph{Square Maze}: routing upper-left to lower-right through open passages): Text Prompt Paraphrase passes cleanly, whereas Vision Prompt Paraphrase (redrawn as diamond stations and linked rails on the same grid) cuts across an unlinked gap. \textbf{(b)} Single-Step Group (\emph{Shortest Path}: fewest-edge route $1\text{--}3\text{--}6\text{--}8\text{--}7$ from green $1$ to red $7$): redrawing circular nodes into square terminals still transfers, matching Single-Step Group retention (\SingleStepVisionRetention{}) versus Multi-Step Group collapse ($0.00\%$).}
\newcommand{\captionTrajectories}{\textbf{Post-Trained Rollouts under Extrapolation.} Rollouts from post-trained VideoGym-LTX-2.3 comparing solved In-Domain source instances (left) against Reference Length Extrapolation instances (right). \textbf{(a)} Single-Step Group Scale (\emph{Tree Path}: connecting blue- and red-ringed tree nodes, $10 \rightarrow 16$ nodes) transfers cleanly (\ScaleMasteredSingleRate{} pass rate across Single-Step Group Scale tasks with $100\%$-solved In-Domain sources). \textbf{(b)} Single-Step Group Mechanism (\emph{Size Sequence}: continuing a constant height step on lines $1$--$8$) fails on an unseen negative step ($8, 6, 4 \rightarrow 2$), fading in height $6$ by replaying upward training growth (\MechMasteredSingleRate{} pass rate across Single-Step Group Mechanism tasks with $100\%$-solved sources, succeeding mainly when training trends still apply). \textbf{(c)} Multi-Step Group Scale (\emph{Bookshelf Sort}: matching the right target via two-book swaps, $5 \rightarrow 10$ books) merges and drops books mid-video before copying the target ($0.00\%$ pass rate across all Multi-Step Group Scale tasks).}
\newcommand{\captionComposition}{\textbf{Post-Trained Rule Composition Fails Across Both Groups.} Rollouts from post-trained VideoGym-LTX-2.3 comparing $100\%$-solved In-Domain component tasks (left) against Reference Length Composition (right; $1.00\%$ across all $20$ Multi-Step Group and $0.00\%$ across all $14$ Single-Step Group tasks, Table~\ref{tab:composition}). \textbf{(a)} Multi-Step Group (\emph{Conveyor Belt} $+$ \emph{Bridge Drop}): a downward conveyor ($\downarrow$) at $(3,2)$ blocks moving up from S, so the reference bridges row~$6$ to G, yet the model walks straight through $\downarrow$ and bridges row~$1$. \textbf{(b)} Single-Step Group (\emph{Subtree} $+$ \emph{Leaves}): asked to ring only leaves inside the purple subtree (node~$8$), the model overlays both templates into their union ($\{1,6,8\}$ plus outside leaves $\{4,2,5\}$).}
\newcommand{\captionScoring}{\textbf{Why VBVR-Pro's Loose Official Scorer Fails to Reflect Actual Correctness.} Comparison on $1{,}500$ Reference Length VBVR-Pro Bench videos (VideoGym-LTX-2.3, VBVR-Pro A14B, and VBVR-Pro 5B RLVR; $500$ each) between VBVR-Pro's continuous scorer ($[0, 1]$, scaled to $0$--$100$) and our human-validated Strict Verifier (Section~\ref{sec:verification}, Appendix~\ref{app:strictvisual}). \textbf{(a) Loose tolerances and background dilution.} On out-of-domain \emph{Venn Triple Intersection} (color only the 3-circle overlap red), VBVR-Pro 5B RLVR spills into an adjacent 2-circle region yet receives $98.3/100$, whereas our Strict Verifier gives $0$. \textbf{(b) Continuous score vs.\ actual solve rate.} Across disjoint 20-point bins ($[0, 20)$ to $[80, 100)$, plotted at midpoints) plus exact $100$, actual solve rates stay far below the $1{:}1$ expected line ($\text{score} = \text{solve rate}$). The shaded gap shows score inflation (continuous score exceeding solve rate): the \ScorerIncorrectCount{} unsolved videos still average $\ScorerIncorrectMean{}/100$ (Table~\ref{tab:scorercomparison}), and $\ScorerPerfectFailureRate{}$ ($55/186$) of $100/100$ videos remain unsolved.}

%% file: generated/main_table.tex
{\setlength{\tabcolsep}{4.6pt}\begin{tabular}{llrrrr}\toprule & & \multicolumn{3}{c}{Full-Video Pass Rate (\%)} & Final-State\\
\cmidrule(lr){3-5}\cmidrule(lr){6-6}
Model & Duration & Overall & Single-Step Group & Multi-Step Group & Pass (\%)\\\midrule
LTX-2.3 (Base) & Reference Length & 0.00\% & 0.00\% & 0.00\% & 0.41\%\\
Wan2.2-I2V-A14B (Base) & Reference Length & 0.00\% & 0.00\% & 0.00\% & 0.81\%\\
Wan2.2-TI2V-5B (Base) & Reference Length & 0.00\% & 0.00\% & 0.00\% & 0.16\%\\
MiniMax-H3 (Base) & Reference Length & 0.89\% & 1.67\% & 0.00\% & 5.77\%\\
\midrule
VideoGym-LTX-2.3 & Fixed Length (81 frames) & 32.20\% & 47.58\% & 14.39\% & 57.72\%\\
\rowcolor{gray!10}\textbf{VideoGym-LTX-2.3} & \textbf{Reference Length} & \textbf{56.34\%} & \textbf{70.45\%} & \textbf{40.00\%} & \textbf{71.38\%}\\
\bottomrule\end{tabular}}

%% file: generated/composition_table.tex
{\setlength{\tabcolsep}{4.6pt}\begin{tabular}{lrrrrr}\toprule & & Component & \multicolumn{3}{c}{Composition Task Acc.}\\
\cmidrule(lr){4-6}
Task Subset & Tasks & Task Acc. & \textbf{Overall} & Single-Step Group & Multi-Step Group\\\midrule
\multicolumn{6}{l}{\emph{Main benchmark ($5$ questions per task)}}\\[1pt]
\hspace{1.8mm}All Composition Tasks & 34 & 70.10\% & \textbf{0.59\%} (1/170) & 0.00\% (0/70) & 1.00\% (1/100)\\
\hspace{1.8mm}Each Component Task Acc.\ $\ge 80\%$ & 22 & 95.61\% & \textbf{0.91\%} (1/110) & 0.00\% (0/60) & 2.00\% (1/50)\\
\hspace{1.8mm}Each Component Task Acc.\ $= 100\%$ & 12 & 100.00\% & \textbf{1.67\%} (1/60) & 0.00\% (0/50) & 10.00\% (1/10)\\
\midrule
\multicolumn{6}{l}{\emph{Expanded audit ($20$ questions per task)}}\\[1pt]
\hspace{1.8mm}All Composition Tasks & 34 & 68.01\% & \textbf{1.32\%} (9/680) & 0.71\% (2/280) & 1.75\% (7/400)\\
\hspace{1.8mm}Each Component Task Acc.\ $\ge 80\%$ & 17 & 97.94\% & \textbf{2.35\%} (8/340) & 0.45\% (1/220) & 5.83\% (7/120)\\
\hspace{1.8mm}Each Component Task Acc.\ $= 100\%$ & 10 & 100.00\% & \textbf{4.00\%} (8/200) & 0.62\% (1/160) & 17.50\% (7/40)\\
\bottomrule\end{tabular}}

%% file: generated/comp_sft_table.tex
{\setlength{\tabcolsep}{7.0pt}\begin{tabular}{lrrr}\toprule Evaluation Slice & Tasks ($n$) & Epoch 10 & $+$ Comp-SFT\\\midrule
In-Domain ($2{:}1$ replay) & 246 (1,230) & 56.34\% (693) & 56.67\% (697)\\
\midrule
Seen Compositions & 11 (55) & 0.00\% (0) & 45.45\% (25)\\
Unseen Compositions (trained families) & 11 (55) & 1.82\% (1) & 18.18\% (10)\\
Unseen Compositions (other families) & 12 (60) & 0.00\% (0) & 0.00\% (0)\\
\rowcolor{gray!10}All Composition Tasks & 34 (170) & 0.59\% (1) & 20.59\% (35)\\
\midrule
Cross-Task & 33 (165) & 0.61\% (1) & 0.00\% (0)\\
\bottomrule\end{tabular}}

%% file: generated/transfer_table.tex
{\footnotesize\setlength{\tabcolsep}{5.2pt}\begin{tabular}{lrrrr}\toprule Evaluation Level & \begin{tabular}[b]{@{}r@{}}VideoGym-\\LTX-2.3\end{tabular} & \begin{tabular}[b]{@{}r@{}}VBVR-Pro\\A14B\end{tabular} & \begin{tabular}[b]{@{}r@{}}VBVR-Pro\\5B SFT\end{tabular} & \begin{tabular}[b]{@{}r@{}}VBVR-Pro\\5B RLVR\end{tabular}\\\midrule
\rowcolor{gray!10}In-Domain & 56.34\% (693/1,230) & 48.80\% (122/250) & 19.20\% (48/250) & 30.80\% (77/250)\\
Text Prompt Paraphrase & 52.60\% (647/1,230) & N/A & N/A & N/A\\
Vision Prompt Paraphrase & 28.48\% (47/165) & 20.00\%$^\dagger$ (5/25) & 0.00\%$^\dagger$ (0/25) & 4.00\%$^\dagger$ (1/25)\\
Extrapolation & 25.77\% (67/260) & 29.23\% (57/195) & 6.67\% (13/195) & 14.36\% (28/195)\\
Composition & 0.59\% (1/170) & 0.00\% (0/20) & 0.00\% (0/20) & 0.00\% (0/20)\\
Cross-Task & 0.61\% (1/165) & 0.00\% (0/10) & 0.00\% (0/10) & 0.00\% (0/10)\\
\midrule Cross-Benchmark & 4.60\% (23/500) & 1.77\% (57/3,220) & 0.68\% (22/3,220) & 0.99\% (32/3,220)\\
\bottomrule\end{tabular}}

%% file: generated/group_family_table.tex
{\setlength{\tabcolsep}{9pt}\begin{tabular}{lrrr}\toprule Family & Single-Step Group & Multi-Step Group & Total\\\midrule
Geometry & 72 & 4 & 76\\
Graph Theory & 17 & 0 & 17\\
In-Context Learning & 16 & 3 & 19\\
Rearrangement Game & 0 & 23 & 23\\
Board Game & 1 & 7 & 8\\
Dynamics Game & 1 & 13 & 14\\
Physics & 1 & 6 & 7\\
Spatial Navigation & 0 & 31 & 31\\
Constraint Grid & 13 & 0 & 13\\
Next State Prediction & 8 & 24 & 32\\
Spatial 3D & 3 & 3 & 6\\
\midrule\rowcolor{gray!10}Total & 132 & 114 & 246\\
\bottomrule\end{tabular}}

%% file: generated/continuous_comparison_table.tex
{\setlength{\tabcolsep}{6.5pt}\begin{tabular}{llrrrrr}\toprule Model & Split & $n$ & Reported Cont. & Evaluated Cont. & Actual Solve Rate & Cont.\ on Unsolved\\\midrule
VideoGym-LTX-2.3 & ID & 250 & N/A & 25.80 & 3.20\% & 23.98\\
VideoGym-LTX-2.3 & OOD & 250 & N/A & 28.96 & 6.00\% & 24.94\\
\rowcolor{gray!10}VideoGym-LTX-2.3 & All & 500 & N/A & 27.38 & 4.60\% & 24.45\\
\addlinespace
VBVR-Pro A14B & ID & 250 & 80.8 & 80.56 & 48.80\% & 67.92\\
VBVR-Pro A14B & OOD & 250 & 53.2 & 52.87 & 24.80\% & 40.31\\
\rowcolor{gray!10}VBVR-Pro A14B & All & 500 & 67.0 & 66.72 & 36.80\% & 51.50\\
\addlinespace
VBVR-Pro 5B SFT & ID & 250 & 64.1 & 63.50 & 19.20\% & 56.54\\
VBVR-Pro 5B SFT & OOD & 250 & 30.0 & 32.97 & 5.20\% & 29.47\\
\rowcolor{gray!10}VBVR-Pro 5B SFT & All & 500 & 47.0 & 48.24 & 12.20\% & 41.93\\
\addlinespace
VBVR-Pro 5B RLVR & ID & 250 & 71.9 & 72.41 & 30.80\% & 64.45\\
VBVR-Pro 5B RLVR & OOD & 250 & 37.7 & 35.95 & 11.60\% & 28.46\\
\rowcolor{gray!10}VBVR-Pro 5B RLVR & All & 500 & 54.8 & 54.18 & 21.20\% & 44.26\\
\midrule
MiniMax-H3 (Base) & ID & 250 & N/A & 34.23 & 2.00\% & 33.22\\
MiniMax-H3 (Base) & OOD & 250 & N/A & 40.81 & 8.00\% & 37.34\\
\rowcolor{gray!10}MiniMax-H3 (Base) & All & 500 & N/A & 37.52 & 5.00\% & 35.22\\
\bottomrule\end{tabular}}

%% file: generated/scorer_failure_table.tex
{\setlength{\tabcolsep}{7.5pt}\begin{tabular}{lrrrr}\toprule Model & $[0, 40)$ & $[40, 80)$ & $[80, 100)$ & $= 100$\\\midrule
VideoGym-LTX-2.3 & 0.28\% (1/358) & 4.40\% (4/91) & 21.88\% (7/32) & 57.89\% (11/19)\\
VBVR-Pro A14B & 2.24\% (3/134) & 20.62\% (20/97) & 49.71\% (85/171) & 77.55\% (76/98)\\
VBVR-Pro 5B RLVR & 2.53\% (5/198) & 6.67\% (7/105) & 39.06\% (50/128) & 63.77\% (44/69)\\
\midrule\rowcolor{gray!10}All Models & 1.30\% (9/690) & 10.58\% (31/293) & 42.90\% (142/331) & 70.43\% (131/186)\\
\bottomrule\end{tabular}}

%% file: generated/complete_results_table.tex
{\scriptsize\setlength{\tabcolsep}{2.7pt}\begin{tabular}{lrrrrrrrrr}\toprule Condition & $n$ & LTX-2.3 & \begin{tabular}[b]{@{}r@{}}VideoGym-\\LTX-2.3\end{tabular} & \begin{tabular}[b]{@{}r@{}}Wan2.2-\\I2V-A14B\end{tabular} & \begin{tabular}[b]{@{}r@{}}VBVR-Pro\\A14B\end{tabular} & \begin{tabular}[b]{@{}r@{}}Wan2.2-\\TI2V-5B\end{tabular} & \begin{tabular}[b]{@{}r@{}}VBVR-Pro\\5B SFT\end{tabular} & \begin{tabular}[b]{@{}r@{}}VBVR-Pro\\5B RLVR\end{tabular} & \begin{tabular}[b]{@{}r@{}}MiniMax-\\H3\end{tabular}\\\midrule
In-Domain / Fixed Length & 1,230 & 0.00\% & 32.20\% & 0.00\% & 1.14\% & 0.00\% & N/A & 1.30\% & N/A\\
\rowcolor{gray!10}In-Domain / Reference Length & 1,230 & 0.00\% & 56.34\% & 0.00\% & 2.28\% & 0.00\% & 0.65\% & 1.22\% & 0.89\%\\
Text Prompt Paraphrase & 1,230 & 0.00\% & 52.60\% & 0.00\% & 1.71\% & 0.00\% & 0.81\% & 1.22\% & 1.22\%\\
Vision Prompt Paraphrase & 165 & 0.00\% & 28.48\% & 0.00\% & 3.64\% & 0.00\% & 1.21\% & 1.21\% & 0.00\%\\
Extrapolation & 260 & 0.00\% & 25.77\% & 0.00\% & 0.77\% & 0.00\% & 0.77\% & 0.00\% & 0.38\%\\
Composition & 170 & 0.00\% & 0.59\% & 0.00\% & 0.00\% & 0.00\% & 0.00\% & 0.00\% & 0.00\%\\
Cross-Task & 165 & 0.00\% & 0.61\% & 0.00\% & 0.00\% & 0.00\% & 0.00\% & 0.00\% & 0.00\%\\
\bottomrule\end{tabular}}

%% file: generated/cross_table.tex
{\footnotesize\setlength{\tabcolsep}{4.8pt}\begin{tabular}{lrrrrrr}\toprule VBVR-Pro Bench Subset & $n$ & \begin{tabular}[b]{@{}r@{}}VideoGym-\\LTX-2.3\end{tabular} & \begin{tabular}[b]{@{}r@{}}VBVR-Pro\\A14B\end{tabular} & \begin{tabular}[b]{@{}r@{}}VBVR-Pro\\5B SFT\end{tabular} & \begin{tabular}[b]{@{}r@{}}VBVR-Pro\\5B RLVR\end{tabular} & \begin{tabular}[b]{@{}r@{}}MiniMax-H3\\(Base)\end{tabular}\\\midrule
In-Domain & 250 & 3.20\% & 48.80\% & 19.20\% & 30.80\% & 2.00\%\\
OOD / Vision Prompt Paraphrase$^\dagger$ & 25 & 0.00\% & 20.00\% & 0.00\% & 4.00\% & 0.00\%\\
OOD / Extrapolation & 195 & 7.69\% & 29.23\% & 6.67\% & 14.36\% & 10.26\%\\
OOD / Composition & 20 & 0.00\% & 0.00\% & 0.00\% & 0.00\% & 0.00\%\\
OOD / Cross-Task & 10 & 0.00\% & 0.00\% & 0.00\% & 0.00\% & 0.00\%\\
\midrule\rowcolor{gray!10}Total & 500 & 4.60\% & 36.80\% & 12.20\% & 21.20\% & 5.00\%\\\bottomrule\end{tabular}}

%% file: generated/official_base_table.tex
{\setlength{\tabcolsep}{10pt}\begin{tabular}{lrrr}\toprule Base Model & ID & OOD & Total\\\midrule
LTX-2.3 & 0.00\% & 1.20\% & 0.60\%\\
Wan2.2-I2V-A14B & 0.00\% & 2.00\% & 1.00\%\\
Wan2.2-TI2V-5B & 0.00\% & 0.00\% & 0.00\%\\
\bottomrule\end{tabular}}

%% file: generated/vbvr_group_table.tex
{\setlength{\tabcolsep}{8.5pt}\begin{tabular}{llrr}\toprule Model & Split & Single-Step Group & Multi-Step Group\\\midrule
VideoGym-LTX-2.3 & ID & 6.15\% (8/130) & 0.00\% (0/120)\\
VideoGym-LTX-2.3 & OOD & 4.88\% (10/205) & 11.11\% (5/45)\\
\rowcolor{gray!10}VideoGym-LTX-2.3 & All & 5.37\% (18/335) & 3.03\% (5/165)\\
\addlinespace
VBVR-Pro A14B & ID & 60.77\% (79/130) & 35.83\% (43/120)\\
VBVR-Pro A14B & OOD & 28.78\% (59/205) & 6.67\% (3/45)\\
\rowcolor{gray!10}VBVR-Pro A14B & All & 41.19\% (138/335) & 27.88\% (46/165)\\
\addlinespace
VBVR-Pro 5B SFT & ID & 26.92\% (35/130) & 10.83\% (13/120)\\
VBVR-Pro 5B SFT & OOD & 6.34\% (13/205) & 0.00\% (0/45)\\
\rowcolor{gray!10}VBVR-Pro 5B SFT & All & 14.33\% (48/335) & 7.88\% (13/165)\\
\addlinespace
VBVR-Pro 5B RLVR & ID & 40.77\% (53/130) & 20.00\% (24/120)\\
VBVR-Pro 5B RLVR & OOD & 14.15\% (29/205) & 0.00\% (0/45)\\
\rowcolor{gray!10}VBVR-Pro 5B RLVR & All & 24.48\% (82/335) & 14.55\% (24/165)\\
\midrule
MiniMax-H3 (Base) & ID & 3.85\% (5/130) & 0.00\% (0/120)\\
MiniMax-H3 (Base) & OOD & 9.76\% (20/205) & 0.00\% (0/45)\\
\rowcolor{gray!10}MiniMax-H3 (Base) & All & 7.46\% (25/335) & 0.00\% (0/165)\\
\bottomrule\end{tabular}}

%% file: generated/polarization_table.tex
{\setlength{\tabcolsep}{6.5pt}\begin{tabular}{lrrrrrrr}\toprule Group & Tasks & 0 Solved & 1--3 Solved & 4 Solved & 5 Solved & $\ge 80\%$ Share & Pass Rate\\\midrule
Single-Step Group & 132 & 22 & 22 & 18 & 70 & 66.67\% & 70.45\%\\
Multi-Step Group & 114 & 45 & 34 & 14 & 21 & 30.70\% & 40.00\%\\
\midrule\rowcolor{gray!10}Total & 246 & 67 & 56 & 32 & 91 & 50.00\% & 56.34\%\\
\bottomrule\end{tabular}}

%% file: generated/family_table.tex
{\setlength{\tabcolsep}{6.5pt}\begin{tabular}{lrrrrrr}\toprule Family & In-Domain & Text Paraphrase & Vision Paraphrase & Extrapolation & Composition & Cross-Task\\\midrule
Geometry & 300/380 & 277/380 & 37/50 & 51/80 & 0/55 & 1/50\\
Graph Theory & 72/85 & 65/85 & 4/10 & 15/20 & 0/10 & 0/10\\
In-Context Learning & 63/95 & 59/95 & 6/15 & 0/20 & 0/15 & 0/15\\
Rearrangement Game & 60/115 & 57/115 & 0/15 & 0/25 & 0/15 & 0/15\\
Board Game & 19/40 & 19/40 & 0/5 & 0/10 & 0/5 & 0/5\\
Dynamics Game & 30/70 & 27/70 & 0/10 & 0/15 & 0/10 & 0/10\\
Physics & 14/35 & 14/35 & 0/5 & 1/5 & 0/5 & 0/5\\
Spatial Navigation & 82/155 & 79/155 & 0/20 & 0/30 & 1/20 & 0/20\\
Constraint Grid & 18/65 & 18/65 & 0/10 & 0/15 & 0/10 & 0/10\\
Next State Prediction & 31/160 & 29/160 & 0/20 & 0/35 & 0/20 & 0/20\\
Spatial 3D & 4/30 & 3/30 & 0/5 & 0/5 & 0/5 & 0/5\\
\midrule\rowcolor{gray!10}Total & 693/1,230 & 647/1,230 & 47/165 & 67/260 & 1/170 & 1/165\\
\bottomrule\end{tabular}}

%% file: generated/checkpoint_table.tex
{\setlength{\tabcolsep}{7.5pt}\begin{tabular}{lrrrrrr}\toprule Condition & $n$ & Epoch 2 & Epoch 4 & Epoch 6 & Epoch 8 & Epoch 10\\\midrule
In-Domain / Fixed Length & 1,230 & 134 & 284 & 325 & 389 & 396\\
\rowcolor{gray!10}In-Domain / Reference Length & 1,230 & 319 & 493 & 577 & 652 & 693\\
Text Prompt Paraphrase & 1,230 & 304 & 471 & 540 & 625 & 647\\
Vision Prompt Paraphrase & 165 & 25 & 41 & 36 & 46 & 47\\
Extrapolation & 260 & 48 & 65 & 56 & 69 & 67\\
Composition & 170 & 0 & 0 & 1 & 1 & 1\\
Cross-Task & 165 & 0 & 0 & 1 & 0 & 1\\
Cross-Benchmark (VBVR-Pro Bench) & 500 & 14 & 18 & 19 & 25 & 23\\
\bottomrule\end{tabular}}

%% file: generated/multimodal_paired_checkpoint_table.tex
{\setlength{\tabcolsep}{7.5pt}\begin{tabular}{lrrrrr}\toprule Epoch & In-Domain Source & Vision Prompt Paraphrase & Retained & Retention & Net Change (pp)\\\midrule
2 & 49/165 (29.70\%) & 25/165 (15.15\%) & 22/49 & 44.90\% & \textcolor{red!70!black}{$-$14.55}\\
4 & 73/165 (44.24\%) & 41/165 (24.85\%) & 37/73 & 50.68\% & \textcolor{red!70!black}{$-$19.39}\\
6 & 78/165 (47.27\%) & 36/165 (21.82\%) & 34/78 & 43.59\% & \textcolor{red!70!black}{$-$25.45}\\
8 & 92/165 (55.76\%) & 46/165 (27.88\%) & 43/92 & 46.74\% & \textcolor{red!70!black}{$-$27.88}\\
\rowcolor{gray!10}10 & 100/165 (60.61\%) & 47/165 (28.48\%) & 45/100 & 45.00\% & \textcolor{red!70!black}{$-$32.12}\\
\bottomrule\end{tabular}}

%% file: generated/diagnostic_table.tex
{\setlength{\tabcolsep}{6.0pt}\begin{tabular}{lrrrrr}\toprule Condition & $n$ & Final-State Pass & Full-Video Pass & Process-Rejected & Rejected Share\\\midrule
In-Domain / Fixed Length & 1,230 & 710 & 396 & 314 & 44.23\%\\
\rowcolor{gray!10}In-Domain / Reference Length & 1,230 & 878 & 693 & 185 & 21.07\%\\
Text Prompt Paraphrase & 1,230 & 853 & 647 & 206 & 24.15\%\\
Vision Prompt Paraphrase & 165 & 66 & 47 & 19 & 28.79\%\\
Extrapolation & 260 & 124 & 67 & 57 & 45.97\%\\
Composition & 170 & 19 & 1 & 18 & 94.74\%\\
Cross-Task & 165 & 1 & 1 & 0 & 0.00\%\\
\bottomrule\end{tabular}}

%% file: generated/paraphrase_table.tex
{\setlength{\tabcolsep}{7.5pt}\begin{tabular}{lrrr}\toprule Condition & Overall ($n=165$) & Single-Step Group ($n=95$) & Multi-Step Group ($n=70$)\\\midrule
In-Domain Source & 60.61\% & 72.63\% & 44.29\%\\
Text Prompt Paraphrase & 60.00\% & 72.63\% & 42.86\%\\
Vision Prompt Paraphrase & 28.48\% & 49.47\% & 0.00\%\\
\midrule
Vision Retention & 45.00\% & 65.22\% & 0.00\%\\
\bottomrule\end{tabular}}

%% file: generated/projection_table.tex
{\setlength{\tabcolsep}{4.8pt}\begin{tabular}{lrrrr}\toprule Evaluation (Matched Source Tasks) & $n$ & All Matched Tasks & Single-Step Group & Multi-Step Group\\\midrule
Text Prompt Paraphrase (246 tasks) & 1,230 & 56.3\% $\rightarrow$ \textbf{52.6\%}  \loss{3.7} & 70.5\% $\rightarrow$ \textbf{65.2\%}  \loss{5.3} & 40.0\% $\rightarrow$ \textbf{38.1\%}  \loss{1.9}\\
Vision Prompt Paraphrase (33 tasks) & 165 & 60.6\% $\rightarrow$ \textbf{28.5\%}  \loss{32.1} & 72.6\% $\rightarrow$ \textbf{49.5\%}  \loss{23.2} & 44.3\% $\rightarrow$ \textbf{0.0\%}  \loss{44.3}\\
Extrapolation: All (52 tasks) & 260 & 60.4\% $\rightarrow$ \textbf{25.8\%}  \loss{34.6} & 83.2\% $\rightarrow$ \textbf{52.0\%}  \loss{31.2} & 39.3\% $\rightarrow$ \textbf{1.5\%}  \loss{37.8}\\
\hspace{2.2mm}Scale Extrapolation (29 tasks) & 145 & 53.1\% $\rightarrow$ \textbf{16.6\%}  \loss{36.6} & 71.1\% $\rightarrow$ \textbf{53.3\%}  \loss{17.8} & 45.0\% $\rightarrow$ \textbf{0.0\%}  \loss{45.0}\\
\hspace{2.2mm}Mechanism Extrapolation (23 tasks) & 115 & 69.6\% $\rightarrow$ \textbf{37.4\%}  \loss{32.2} & 90.0\% $\rightarrow$ \textbf{51.2\%}  \loss{38.8} & 22.9\% $\rightarrow$ \textbf{5.7\%}  \loss{17.1}\\
Composition (indep.\ $\prod_i p_i$, 34 tasks) & 170 & 60.8\% $\rightarrow$ \textbf{0.6\%}  \loss{60.2} & 82.9\% $\rightarrow$ \textbf{0.0\%}  \loss{82.9} & 45.4\% $\rightarrow$ \textbf{1.0\%}  \loss{44.4}\\
\bottomrule\end{tabular}}

%% file: generated/extrapolation_table.tex
{\setlength{\tabcolsep}{6.5pt}\begin{tabular}{llrrrrrr}\toprule & & \multicolumn{3}{c}{Single-Step Group} & \multicolumn{3}{c}{Multi-Step Group}\\
\cmidrule(lr){3-5}\cmidrule(lr){6-8}
Type & Source Subset & $n$ & Source & Extrap. & $n$ & Source & Extrap.\\\midrule
Scale & All & 45 & 71.11\% & 53.33\% & 100 & 45.00\% & 0.00\%\\
Scale & 100\% & 30 & 100.00\% & 80.00\% & 25 & 100.00\% & 0.00\%\\
Mechanism & All & 80 & 90.00\% & 51.25\% & 35 & 22.86\% & 5.71\%\\
Mechanism & 100\% & 60 & 100.00\% & 55.00\% & 0 & N/A & N/A\\
\bottomrule\end{tabular}}

%% file: generated/n20_scaling_table.tex
{\scriptsize\setlength{\tabcolsep}{4.0pt}\begin{tabular}{lrrrrrrr}\toprule & & \multicolumn{3}{c}{Passes by Question Split} & \multicolumn{2}{c}{Expanded Total by Group} & Tasks\\
\cmidrule(lr){3-5}\cmidrule(lr){6-7}\cmidrule(lr){8-8}
Evaluation & Tasks & Orig.\ (5) & Added (15) & \textbf{Total (20)} & Single-Step & Multi-Step & $\ge 1$ Pass\\\midrule
Matched In-Domain & 73 & 234/365 (64.11\%) & 661/1,095 (60.37\%) & \textbf{895/1,460 (61.30\%)} & 629/760 (82.76\%) & 266/700 (38.00\%) & 57/73\\
\hspace{1.5mm}Extrap.\ Sources & 52 & 157/260 (60.38\%) & 441/780 (56.54\%) & 598/1,040 (57.50\%) & 405/520 (77.88\%) & 193/520 (37.12\%) & 38/52\\
\hspace{1.5mm}Comp.\ Sources & 38 & 128/190 (67.37\%) & 350/570 (61.40\%) & 478/760 (62.89\%) & 315/380 (82.89\%) & 163/380 (42.89\%) & 31/38\\
\midrule
Extrapolation & 52 & 67/260 (25.77\%) & 197/780 (25.26\%) & \textbf{264/1,040 (25.38\%)} & 257/500 (51.40\%) & 7/540 (1.30\%) & 20/52\\
Composition & 34 & 1/170 (0.59\%) & 8/510 (1.57\%) & \textbf{9/680 (1.32\%)} & 2/280 (0.71\%) & 7/400 (1.75\%) & 4/34\\
Cross-Task & 33 & 1/165 (0.61\%) & 0/495 (0.00\%) & \textbf{1/660 (0.15\%)} & 1/460 (0.22\%) & 0/200 (0.00\%) & 1/33\\
\bottomrule\end{tabular}}

%% file: generated/n20_matched_table.tex
{\setlength{\tabcolsep}{5.5pt}\begin{tabular}{lrrrrr}\toprule & & Matched Source & \multicolumn{3}{c}{Target Evaluation (20/task)}\\
\cmidrule(lr){4-6}
Target Level \& Task Subset & Tasks & Reference (20/task) & \textbf{Overall} & Single-Step & Multi-Step\\\midrule
Extrapolation: All tasks & 52 & 598/1,040 (57.50\%) & \textbf{264/1,040 (25.38\%)} & 257/500 (51.40\%) & 7/540 (1.30\%)\\
\hspace{1.8mm}Source Task Acc.\ $\ge 80\%$ & 26 & 503/520 (96.73\%) & \textbf{225/520 (43.27\%)} & 224/380 (58.95\%) & 1/140 (0.71\%)\\
\hspace{1.8mm}Source Task Acc.\ $= 100\%$ & 19 & 380/380 (100.00\%) & \textbf{191/380 (50.26\%)} & 191/300 (63.67\%) & 0/80 (0.00\%)\\
\midrule
Composition: All tasks & 34 & 57.50\% ($\prod_i p_i$)$^\dagger$ & \textbf{9/680 (1.32\%)} & 2/280 (0.71\%) & 7/400 (1.75\%)\\
\hspace{1.8mm}Each Component Task Acc.\ $\ge 80\%$ & 17 & 95.65\% ($\prod_i p_i$) & \textbf{8/340 (2.35\%)} & 1/220 (0.45\%) & 7/120 (5.83\%)\\
\hspace{1.8mm}Each Component Task Acc.\ $= 100\%$ & 10 & 100.00\% ($\prod_i p_i$) & \textbf{8/200 (4.00\%)} & 1/160 (0.62\%) & 7/40 (17.50\%)\\
\bottomrule\end{tabular}}

%% file: generated/n20_pass_audit_table.tex
{\setlength{\tabcolsep}{4.5pt}\begin{tabularx}{\linewidth}{>{\raggedright\arraybackslash}p{4.35cm}lrr>{\raggedright\arraybackslash}X}\toprule Task & Group & Passes & Orig.\ + Added & Frame-by-Frame Summary\\\midrule
\multicolumn{5}{l}{\emph{Composition ($34$ tasks, $n = 680$; $9$ passing videos)}}\\[1pt]
\hspace{1.5mm}Conveyor Belt + Bridge Drop\newline\hspace*{1.5mm}{\scriptsize(\texttt{bridge\_conveyor})} & Multi-Step & 5/20 & 0/5 + 5/15 & Component task acc.\ 100\%, 100\%; all 5 passes on downward conveyors (5 of 7 down vs.\ 0 of 13 right/up/left).\\
\hspace{1.5mm}Bridge Drop + Arrow Gate\newline\hspace*{1.5mm}{\scriptsize(\texttt{bridge\_arrow})} & Multi-Step & 2/20 & 1/5 + 1/15 & Component task acc.\ 100\%, 100\%; shortest bridge path never enters the arrow-constrained cell.\\
\hspace{1.5mm}Polygon Side Step + Color Cycle\newline\hspace*{1.5mm}{\scriptsize(\texttt{polygon\_color})} & Single-Step & 1/20 & 0/5 + 1/15 & Component task acc.\ 100\%, 100\%; all 20 draw octagon, only 1 cycles to card 1 (10 copy card 2, 9 copy card 3).\\
\hspace{1.5mm}N-Queens + Star Battle\newline\hspace*{1.5mm}{\scriptsize(\texttt{queens\_regions})} & Single-Step & 1/20 & 0/5 + 1/15 & Component task acc.\ 10\%, 70\%; valid $6\times 6$ layout (2 satisfy N-Queens, 2 Star Battle, 1 both).\\
\hspace{1.5mm}Other 30 Composition tasks & 12 SS, 18 MS & 0/600 & 0/150 + 0/450 & Zero passes across all 30 tasks (including 0/140 on the other 7 tasks with 100\% component tasks).\\
\midrule
\multicolumn{5}{l}{\emph{Cross-Task ($33$ tasks, $n = 660$; $1$ passing video)}}\\[1pt]
\hspace{1.5mm}Half-Plane Intersection\newline\hspace*{1.5mm}{\scriptsize(\texttt{halfplane\_intersection})} & Single-Step & 1/20 & 1/5 + 0/15 & Canvas center satisfies all half-planes in every question, allowing a single center-cell pass.\\
\hspace{1.5mm}Other 32 Cross-Task tasks & 22 SS, 10 MS & 0/640 & 0/160 + 0/480 & Zero passes across all 32 tasks.\\
\bottomrule\end{tabularx}}

%% file: generated/pass5_table.tex
{\footnotesize\setlength{\tabcolsep}{4.0pt}\begin{tabular}{lrrrrrrr}\toprule Level & Tasks ($n$) & Seeds 10--14 & Seed-10 & Mean pass@1 & \textbf{pass@5} & $0\%$ Tasks ($s_{10} \rightarrow @5$) & Final-State ($s_{10} \rightarrow @5$)\\\midrule
Composition & 34 (170) & 1, 1, 1, 2, 2 & 0.59\% (1) & 0.82\% (7/850) & \textbf{1.18\% (2)} & 33 $\rightarrow$ 32 (94.12\%) & 11.18\% $\rightarrow$ 11.76\%\\
Cross-Task & 33 (165) & 1, 0, 0, 0, 0 & 0.61\% (1) & 0.12\% (1/825) & \textbf{0.61\% (1)} & 32 $\rightarrow$ 32 (96.97\%) & 0.61\% $\rightarrow$ 0.61\%\\
\bottomrule\end{tabular}}

%% file: generated/comp_sft_detail_table.tex
{\footnotesize\setlength{\tabcolsep}{4.0pt}\renewcommand{\arraystretch}{0.98}\begin{tabular}{llr@{\hspace{11pt}}llr}\toprule \multicolumn{3}{c}{Seen Compositions ($11$ tasks, $n = 55$)} & \multicolumn{3}{c}{Unseen Compositions in Trained Families ($11$ tasks, $n = 55$)}\\
\cmidrule(r{9pt}){1-3}\cmidrule(l{2pt}){4-6}
Task & Fam. & Pass ($c/5$) & Task & Fam. & Pass ($c/5$)\\\midrule
Size Sequence + Color Cycle & ICL & 0/5 $\rightarrow$ 5/5 & Polygon Side Step + Color Cycle & ICL & 0/5 $\rightarrow$ 5/5\\
Growth Sequence + Color Cycle & ICL & 0/5 $\rightarrow$ 4/5 & Bridge Drop + Arrow Gate & Nav. & 1/5 $\rightarrow$ 4/5\\
Subtree + Leaves & Graph & 0/5 $\rightarrow$ 5/5 & One-Way Portals + Conveyor Belt & Nav. & 0/5 $\rightarrow$ 1/5\\
Conveyor Belt + Bridge Drop & Nav. & 0/5 $\rightarrow$ 3/5 & Column Gravity + Candy Special & Dyn. & 0/5 $\rightarrow$ 0/5\\
One-Way Portals + Arrow Gate & Nav. & 0/5 $\rightarrow$ 4/5 & Point Rotation + Midpoint & Geom. & 0/5 $\rightarrow$ 0/5\\
Candy Special + Column Gravity & Dyn. & 0/5 $\rightarrow$ 4/5 & Midpoint + Reflection + Point Rotation & Geom. & 0/5 $\rightarrow$ 0/5\\
Midpoint + Point Rotation & Geom. & 0/5 $\rightarrow$ 0/5 & Projection + Point Rotation & Geom. & 0/5 $\rightarrow$ 0/5\\
Reflection + Midpoint & Geom. & 0/5 $\rightarrow$ 0/5 & Midpoint + Parallel Line & Geom. & 0/5 $\rightarrow$ 0/5\\
Projection + Midpoint & Geom. & 0/5 $\rightarrow$ 0/5 & Point Rotation + Parallel Line & Geom. & 0/5 $\rightarrow$ 0/5\\
Midpoint + Angle Bisector & Geom. & 0/5 $\rightarrow$ 0/5 & Circle Inversion + Midpoint & Geom. & 0/5 $\rightarrow$ 0/5\\
Reflection + Point Rotation & Geom. & 0/5 $\rightarrow$ 0/5 & LCA + Subtree + Diameter & Graph & 0/5 $\rightarrow$ 0/5\\
\midrule
\multicolumn{2}{l}{Unseen in Other $6$ Families ($12$ tasks, $n = 60$)} & 0/60 $\rightarrow$ 0/60 & \multicolumn{2}{l}{All Composition Tasks ($34$ tasks, $n = 170$)} & 1/170 $\rightarrow$ 35/170\\
\bottomrule\end{tabular}}